\documentclass{article} % For LaTeX2e
\usepackage{iclr2027_conference,times}

\usepackage{amsmath,amsfonts,bm}

\def\eqref#1{equation~\ref{#1}}
\def\1{\mathbbm{1}}

\DeclareMathAlphabet{\mathsfit}{\encodingdefault}{\sfdefault}{m}{sl}
\SetMathAlphabet{\mathsfit}{bold}{\encodingdefault}{\sfdefault}{bx}{n}

\usepackage[utf8]{inputenc} % allow utf-8 input
\usepackage[T1]{fontenc}    % use 8-bit T1 fonts
\usepackage{url}            % simple URL typesetting
\usepackage{booktabs}       % professional-quality tables
\usepackage{amsfonts}       % blackboard math symbols
\usepackage{nicefrac}       % compact symbols for 1/2, etc.
\usepackage{microtype}      % microtypography
\usepackage{xcolor}         % colors
\usepackage{tcolorbox}
\usepackage{microtype}
\usepackage{graphicx}
\usepackage{subfigure}
\usepackage{enumitem}
\usepackage{booktabs} % for professional tables
\usepackage{multirow}
\usepackage{paracol}
\usepackage{colortbl}

\usepackage[ruled,linesnumbered]{algorithm2e}
\usepackage{algorithmic}

\usepackage{amsmath}
\usepackage{amssymb}
\usepackage{mathtools}
\usepackage{amsthm}
\usepackage{hyperref}
\usepackage[capitalize]{cleveref}

\theoremstyle{plain}
\newtheorem{theorem}{Theorem}[section]
\newtheorem{proposition}[theorem]{Proposition}

\theoremstyle{definition}

\newtheorem{remark}[theorem]{Remark}
\crefname{assumption}{Assumption}{Assumptions}
\Crefname{assumption}{Assumption}{Assumptions}

\newcolumntype{C}[1]{>{\centering\arraybackslash}m{#1}}
\newcolumntype{X}{>{\centering\arraybackslash}m{1cm}}
\newcolumntype{Y}{>{\centering\arraybackslash}m{1.4cm}}
\newcolumntype{Z}{>{\centering\arraybackslash}m{2cm}}
\usepackage{xcolor}
\usepackage{soul}
\usepackage[normalem]{ulem}

\newif\ifcomments
\commentstrue
\ifcomments
\newcommand{\sheng}[1]{%
	{\color{blue}~[Sheng: #1]}%
}

\else
\newcommand{\sheng}[1]{}

\fi

\def\alg{{\texttt{SCALE}}}

\title{Learning to Evolve: Skill–Policy~Co\mbox{-}Evolution for Self-Evolving Agents}

\author{Xingyuan Hua\textsuperscript{\rm 1}, Sheng Yue\textsuperscript{\rm 2}\thanks{Correspondence to: \texttt{yuesh5@mail.sysu.edu.cn}}, Yuyao Wang\textsuperscript{\rm 3}, Ju Ren\textsuperscript{\rm 1}\\
	\textsuperscript{\rm 1}Department of Computer Science and Technology, Tsinghua University, \\
	\textsuperscript{2}School of Cyber Science and Technology, Sun Yat-sen University, \\
	\textsuperscript{3}Institute of Medical Technology and National Biomedical
	Imaging Center, Peking University
}
\iclrfinalcopy % Uncomment for camera-ready version, but NOT for submission.
\begin{document}
	
	\maketitle
	
	\begin{abstract}
		Agent self-evolution has garnered increasing attention, where LLM agents improve their policies by extracting and internalizing reusable skills from their own interactions. However, we find that current methods can exhibit \emph{evolutionary stagnation}, where policy improvement gradually diminishes over successive evolution rounds as skill-extraction quality degrades and skill extraction becomes increasingly misaligned with policy optimization. In this paper, we introduce a skill-policy co-evolution method (\alg{}) that evaluates candidate skills by their effects on long-term policy evolution. Specifically, \alg{} learns a skill-conditioned velocity field to model how each skill transforms the trajectory distribution and constructs an evolution-aware reward based on the Wasserstein distance to a reward-reweighted target distribution. It enables the agent to continuously extract skills aligned with its evolving policy and sustain improvement across evolution rounds. We evaluate \alg{} on nine challenging benchmarks spanning scientific reasoning, coding, agentic tasks, GUI control, and real-world environment learning. The results show that \alg{} consistently surpasses existing methods across diverse model scales and exhibits strong active learning capability from interaction.
	\end{abstract}
	\section{Introduction}
	Recent advances in agentic RL have demonstrated transformative impact across a wide range of real-world domains, where agents continuously interact with dynamic environments and improve their decision-making policies~\citep{wang2023air,yue2024ollie,yue2024leverage,zhu2026edgebench,geng2026deep}. Yet, existing methods still struggle in long-horizon and subjective tasks, such as AI coding~\citep{wang2025mllm,kong2025mobileworld,zhang2025evolvesearch}, web navigation~\citep{deng2023mind2web,kong2026mobileworld,hua2026context}, and embodied control~\citep{yue2024momentum,yue2024federated,yue2024momentumton,zhang2025agentworld,liu2026worldmemarena}, because it is difficult to accurately evaluate the value of each intermediate step or generated action, causing agents to over-optimize superficial reward signals, exploit imperfect verifiers, and converge to behaviors that appear successful under the feedback but fail to reflect genuine task-solving ability~\citep{sun2026ktae,chenhista}.
	
	Very recently, research has shifted towards \textit{agentic self-evolution}, where agents can enhance their problem-solving capability without relying on external knowledge or guidance~\citep{yu2025guided,xia2025live,yue2026dr,zhao2026self,yang2026opid,hua2026learning}. In a typical self-evolving framework, an agent interacts with the environment and summarizes reusable skills from its own trajectories. Equipped with these skills, agent can generate dense training guidance to refine its policy, without depending on human annotations or external teachers~\citep{zhang2026skillcomposer,ju2026embodiskill,cheng2026mem2evolve}. Such self-improving paradigms are expected to continuously improve task-solving capability by accumulating interaction experience and correcting previous mistakes, and have shown great potential for building agents that can autonomously evolve their capabilities, including agentic search~\citep{jin2025search,chen2025research} and scientific discovery~\citep{zhu2026toward,du2026mlevolve}.
	
	\begin{figure}[h]
		\centering
		\includegraphics[width=\linewidth]{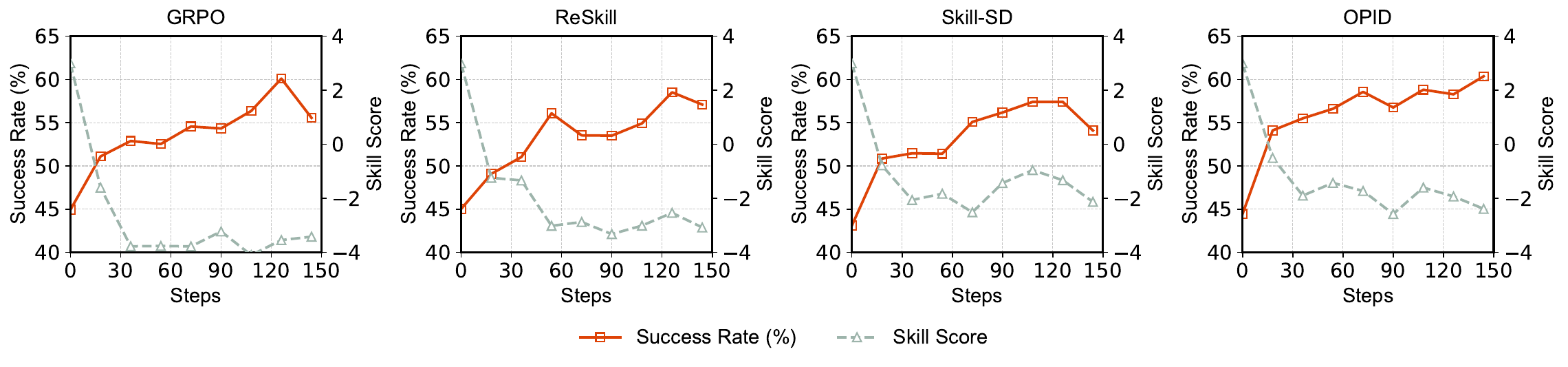}
		\vspace{-2em}
		\caption{Efficiency of self-evolution and skill extraction evaluation in SkillsBench~\citep{li2026skillsbench}.}
		\vspace{-1em}
		\label{fig:introduction}
	\end{figure}
	
	Albeit achieving promising performance, we find that current self-evolution methods typically suffer from \textit{evolutionary stagnation}, that is, the effectiveness of self-evolution gradually diminishes as the policy improves (as illustrated in \cref{fig:introduction}), easily trapping the agent in a plateau where further self-improvement becomes increasingly difficult. The underlying reason primarily lies in \textit{insufficient skill extraction}. On the one hand, self-generated skills are often low-informative because current general models are mainly trained goal-oriented rather than skill-oriented~\citep{li2026skillsbench}. As a result, the generated skills may only capture superficial patterns that help the current trajectory, but fail to encode general principles that can serve as reliable contexts for evolution.
	On the other hand, the agent's skill extraction capability may gradually degrade during policy improvement. This is because policy updates cause the reasoning patterns to gradually become specialized toward executing the desired behavior without extra context, weakening the ability to identify skills that signal further opportunities for improvement (see dashed lines in \cref{fig:introduction}).
	
	This paper aims to answer: \emph{``how to enhance an agent's skill extraction capability for self-evolution?''} A straightforward solution for skill extraction training is to maximize the performance gain induced by the skills. It, however, suffers from \textit{skill-policy misalignment}, where the skill-extraction gradient conflicts with the policy-optimization gradient, potentially driving the policy away from improvement (see details in \cref{sec:challenge}). This is because the model may improve the skill-induced performance gain by degrading the performance of current policy, rendering the training process unstable for policy improvement. Instead, a more reasonable approach is to train skill extraction from a perspective of evolution, such that the agent can learn to continuously extract skills that support sustained policy improvement. Although promising, it is highly challenging to obtain an evolved policy that faithfully reflects the effect of the extracted skill and evaluate it without external guidance .
	
	To tackle this challenge, we introduce \underline{S}kill–Policy \underline{C}o-Evolution via Flow-Based \underline{A}ssessment for \underline{L}ong-Term Self-\underline{E}volution (\alg{}), which continuously extracts reusable skills and internalizes them to sustain long-term improvement, capable of maintaining skill extraction capability throughout policy optimization and effectively leveraging environmental interaction for test-time adaptation. First, we introduce a skill-induced velocity field, which characterizes the distributional effect of extracted skills, thereby enabling us to simulate policy evolution without repeated rollouts. To accurately evaluate the utility of skills, we design an evolution-aware reward that measures how well the skill can produce meaningful long-term policy evolution, effectively reducing skill-policy misalignment. Furthermore, we develop a skill--policy co-evolution method, which iteratively trains skill extraction and skill internalization, leading to continual and steady policy improvement.
	
	We systematically evaluate the proposed method across $9$ challenging environments, including scientific reasoning, coding, and GUI control. The results demonstrate that \alg{} significantly improves self-evolution performance across all environments, consistently outperforming existing methods by $30\%$ to $50\%$ in terms of relative improvement. Moreover, to the best of our knowledge, \alg{} is the first self-evolution framework demonstrated to scale to models with up to $397$B parameters, highlighting its scalability to large-scale agentic models. Further, \alg{} preserves its skill extraction capability throughout policy optimization, continuously producing informative and reusable skills that provide a reliable foundation for sustained evolution. In addition, we observe that \alg{} more effectively leverages environmental interaction at test time to actively learn from accumulated feedback, summarize new experience, and progressively refine its subsequent decisions.
	
	\section{Related Work}
	\paragraph{Agent Self-evolution.} Agent self-evolution has recently attracted significant attention, as it enables agents to improve their problem-solving capability by learning from their own interactions, feedback, and generated trajectories~\citep{wu2025evolver,ye2026online,fan2026evolving}. One line of work focuses on reward-driven policy optimization, where agents use internal or external rewards to reinforce successful behaviors and suppress failed ones~\citep{sun2026ktae,chenhista,hua2026learning}. However, such methods usually require task-specific reward engineering and primarily optimize policy behavior under scalar feedback. Beyond direct policy optimization, some recent methods propose to extract reusable skills from trajectories or feedback~\citep{yang2026skillopt,xia2026skillrl,zhang2026skillevolver,lu2026skill0,yang2026self}. \citet{he2026reskill} propose to create new skills from interaction, so that gathered skills can be aligned with the evolving policy.
	\citet{zheng2026group} utilize an extra LLM judge to score the extracted skills for self-reflection training. \citet{wu2026seed} utilize SFT to equip the agent with the capability to analyze completed trajectories. Albeit with promising results, these methods primarily focus on improving the quality of extracted skills at the current policy stage, without explicitly considering how the skill extraction capability itself should co-evolve with the continuously improving policy. Consequently, the agent may improve its current policy while failing to enhance or preserve its ability to extract informative skills, thereby limiting the efficiency of long-term self-evolution.
	
	\paragraph{Model Distillation.}
	Model distillation refers to training the student to mimic the teacher’s behavior, and has recently attracted significant attention as it provide dense training signal for stable policy optimization~\citep{agarwal2024policy,xu2024speculative,gu2024minillm,xiao2026mimo}.
	However, these approaches largely rely on powerful teacher model to transfer valuable knowledge, which inherently imposes an upper bound on the performance achievable during training.
	More recently, researches have attempt to overcome this limitation by utilizing LLMs' powerful mechanism for using feedback~\citep{snell2022learning}, where a model conditioned on additional information acts as a teacher for a version of itself without that information~\citep{yang2024self,zhao2026self}. \citet{shenfeld2026self} rephrase the answer into an extra context to construct the teacher model for knowledge transfer without modifying the model parameters. \citet{qi2025context} utilize on-policy sample from student and internalize these context-induced knowledge via soft distillation, offering a more robust alternative to traditional fine-tuning. \citet{hubotter2026reinforcement} incorporate environmental feedback (i.e. code execution results) as additional input to the teacher, which enables the teacher to extract and transfer the reasoning induced by reflection. \citet{li2026learning} aim to extract more value from environmental textual feedback via variational inference, ensuring the teacher’s assessment capabilities scale alongside the student’s reasoning. Albeit with promising results, these methods cannot be directly applied to agentic tasks, as such tasks typically lack a definitive ground-truth answer or clear environmental feedback, and their multi-step nature makes it difficult to obtain reliable, immediate correctness signals from intermediate states.
	
	\section{Preliminaries}
	\paragraph{Agentic Self-Evolution}
	In agentic self-evolution, agent interacts with the environment, summarizes reusable skills and internalizes these capabilities to enrich agent's understanding of the dynamic. At each discrete time step $t = 1, 2, \ldots, T$, the agent observes the current state $s_t \in \mathcal{S}$ and produces a textual action $a_t \in \mathcal{V}^n$, where $\mathcal{V}$ denotes the token vocabulary and $n$ is the maximum generation length. The environment then returns a scalar reward $r_t \in [0,R_{max}]$ along with the next state $s_{t+1}$. An episode is thus represented as a trajectory:
	\begin{align}
		\tau = \{(s_1, a_1, r_1), \ldots, (s_T, a_T, r_T)\}.
	\end{align}
	The agent’s behavior is generated from a policy $\pi_\theta(a_t|s_t)$, parameterized by \(\theta\), which defines a distribution over textual actions conditioned on the current state  $s_t$. We utilize trajectory-level reward $R(\tau)\in\{0,1\}$, as rewards are sparse and terminal in practical agentic environments. Therefore, the learning objective is to maximize the expected trajectory reward:
	\begin{align}
		\max_\theta J(\pi_\theta)\doteq \mathbb{E}_{\tau\sim \pi_\theta}[R(\tau)].
		\label{eq:objective}
	\end{align}
	Under this formulation, the agent interacts with the environment and samples a group of trajectories, denoted as $\{\tau_i\}_{i=1}^G$. Then, we prompt the agent with instruction $p_{\rm ext}$ (see details in \cref{sec:instruction_templates}) to summarize reusable skill $c$ from the sampled trajectories:
	\begin{align}
		\label{eq:context_generation}
		c\sim \pi_\theta(\cdot|p_{\rm ext},\{\tau_i\}_{i=1}^G).
	\end{align}
	With the extracted skill, we then internalize it into model's parameters via on-policy distillation, which provides token-level guidance for efficient training~\citep{tang2025few}. To be specific, current studies~\citep{xiao2026mimo} approximate the gradient as:
	\begin{align}
		\label{eq:distill}
		\nabla_\theta\mathcal{L}(\theta)=\mathbb{E}_{a\sim \pi_\theta(\cdot|s)}\Big[\sum_{l=1}^L(\log\pi_\theta(a_{l}|s,a_{<l})-\log\pi_\theta(a_{l}|s,c,a_{<l}))\nabla_\theta\log\pi_\theta(a_l|s,a_{<l})\Big].
	\end{align}
	Through repeated interaction, skill extraction, and internalization, the agent progressively transforms reusable internal feedback and skills into persistent parametric knowledge, enabling continual policy improvement in dynamic environments.
	
	\paragraph{Flow Matching}
	Flow matching provides a simulation-free framework for learning continuous transformations between probability distributions~\citep{lipmanflow}. 
	Let $p_0(x)$ denote a source distribution and $p_1(x)$ denote a target distribution over a continuous space $\mathcal{X} \subseteq \mathbb{R}^d$. 
	The goal is to learn a time-dependent velocity field $v_\phi(x,t): \mathcal{X} \times [0,1] \rightarrow \mathbb{R}^d$ that transports samples from $p_0$ to $p_1$ through the ordinary differential equation
	\begin{equation}
		\frac{d x_t}{dt} = v_\phi(x_t,t), 
		\quad x_0 \sim p_0,
		\quad x_1 \sim p_1.
	\end{equation}
	The distribution of $x_t$ at time $t$ is denoted by $p_t$, where $p_t$ defines a probability path satisfying $p_{t=0}=p_0$ and $p_{t=1}=p_1$. Therefore, learning the velocity field $v_\phi$ amounts to learning how probability mass should move from the source distribution to the target distribution. Flow matching trains $v_\theta$ by matching it to a prescribed target velocity field $u_t(x)$ associated with a predefined probability path $\{p_t\}_{t \in [0,1]}$. 
	The ideal flow matching objective is:
	\begin{equation}
		\mathcal{L}_{\mathrm{FM}}(\phi)=\mathbb{E}_{t \sim \mathcal{U}(0,1), \, x_t \sim p_t}\left[\left\|v_\phi(x_t,t) - u_t(x_t)\right\|_2^2\right].
	\end{equation}
	
	\section{Challenge}
	\label{sec:challenge}
\begin{figure}[h]
		\centering
		\includegraphics[width=\linewidth]{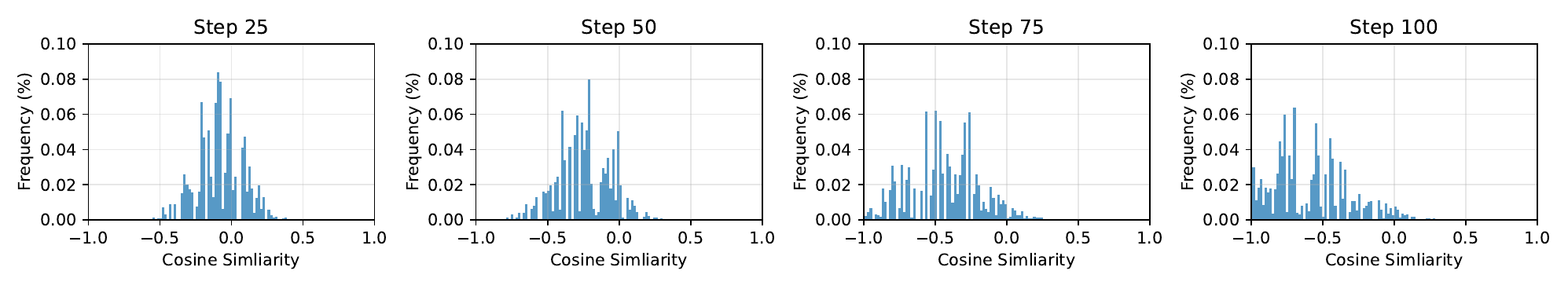}
		\vspace{-2em}
		\caption{Distribution of cosine similarity between skill gradient and policy gradient at different training step. We experiment on EdgeBench~\citep{zhu2026edgebench} with Qwen3.5-397B.}
		\label{fig:dist}
	\end{figure}

	In this section, we emphasize the difficulty of evaluating the extracted skill during self-evolution. First, we introduce a naive objective, which maximizes the performance gain caused by the skill $c$:
	\begin{align}
		\label{eq:skill}
		\max_\theta\mathbb{E}_{\tau_i\sim \pi_\theta,c\sim\pi_\theta(\cdot|p_{\rm ext},\{\tau_i\}_{i=1}^G)}[J(\pi_\theta(\cdot|\cdot,c))-J(\pi_\theta)].
	\end{align}
	Although \cref{eq:skill} directly optimizes the improvement brought by the extracted skill, it is extremely difficult to optimize in practice. 
	As illustrated in \cref{fig:dist}, we empirically measure the cosine similarity between the gradients of skill extraction and policy distillation throughout training, and observe that the two gradients become increasingly conflicting as the policy improves.
	
	The reason for this conflict is that the objective only evaluates the performance difference after conditioning on the extracted skill, providing limited guidance for identifying and optimizing reusable behavioral changes from the interaction experience. The limited guidance makes it difficult to reliably optimize skill extraction and leaves room for an easier optimization shortcut: increasing the skill improvement by degrading the original (skill-free) policy. Consequently, skill extraction can favor updates that are detrimental to the policy being optimized, leading to conflicting gradient directions between skill extraction and skill internalization.
	
	To this end, rather than evaluating a skill by its performance improvement over the current policy, we assess whether the policy evolved by the skill $\pi_{c}$ approaches a desirable target policy $\pi_{\rm tar}$:
	\begin{align}
		\label{eq:skill_objective}
		\max_\theta\mathbb{E}_{\tau_i\sim \pi_\theta,c\sim\pi_\theta(\cdot|p_{\rm ext},\{\tau_i\}_{i=1}^G)}[-\mathcal{D}\big(\pi_{\rm tar},\pi_{c}\big)].
	\end{align}
	This formulation directly evaluates the quality of the skill-induced policy against a desirable target, such that degrading the current policy cannot increase the skill objective. However, realizing this objective faces two key challenges. First, accurately obtaining the evolved policy $\pi_c$ is non-trivial, as it should characterize the policy resulting from sufficiently evolving under the extracted skill rather than merely its immediate effect on the current policy. Second, an explicit target policy $\pi_{\rm tar}$ is generally unavailable in self-evolution, since there is no external teacher provided.
	
	\section{Skill Extraction and Policy Optimization Co-Evolution}
\begin{figure}[h]
		\centering
		\vspace{-0.5em}
		\includegraphics[width=\linewidth]{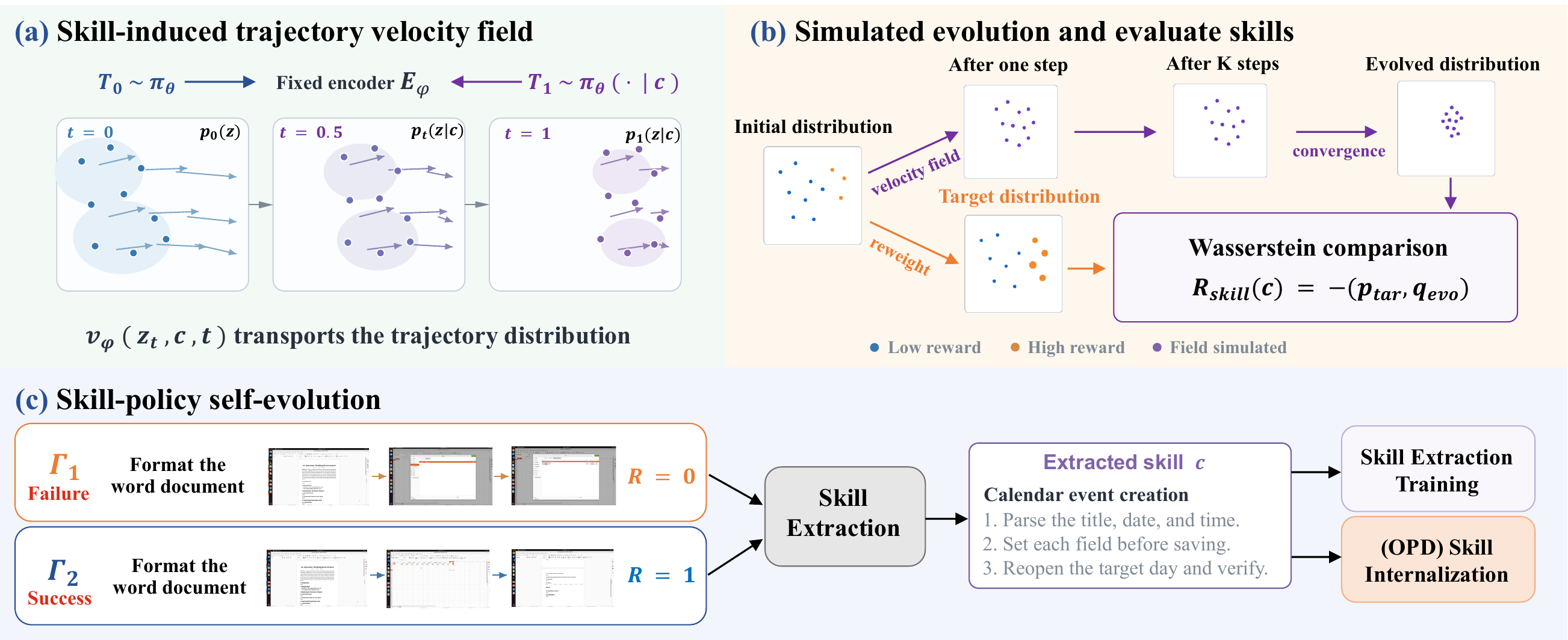}
		\vspace{-2em}
		\caption{Overview of \alg{}.}
		\vspace{-1.5em}
		\label{fig:overview}
	\end{figure}

	In this section, we introduce a skill extraction and policy co-evolution method that can consistently improve agent's task-solving capability through interaction with the environment, while preserving its skill extraction capability. \cref{fig:overview} illustrates the full pipeline, which consists of three stages: skill-induced velocity field, skill extraction evaluation, and policy optimization.
	\subsection{Skill-Induced Trajectory Velocity Field}
	As the policies involved in \cref{eq:skill_objective} are not directly accessible, we reformulate it from a distributional perspective, where a generated skill should induce a meaningful transformation of the trajectory distribution produced by the current policy. To characterize this transformation, we aim to model how each trajectory should be evolved when conditioned on $c$. Inspired by the generalization capability of neural fields~\citep{gao2026flow}, which can extend skill-induced transformations from finitely sampled trajectory pairs to nearby regions of the trajectory space (see empirical validation in \cref{sec:evolution_step}), we model the distributional change before and after conditioning on the extracted skill as a velocity field.
	
	Specifically, given a group of trajectories $\{\tau_i\}_{i=1}^G\sim p_\theta(\tau)$, the agent generates a skill $c\sim \pi_\theta(\cdot|p_{\rm ext},\{\tau_i\}_{i=1}^G)$. Then, we denote the initial distribution $p_0=p_\theta(\tau)$ and the final distribution $p_1=p_\theta(\tau|c)$. Since trajectories are discrete, we perform flow matching in the trajectory representation space, where we encode the trajectory $\tau$ into $z=E_\psi(\tau)$ with a fixed representation model (parameterized by $\psi$). The interpolation path is defined as:
	\begin{align}
		z_t=(1-t)z_0+tz_1,\qquad t\sim\mathcal{U}(0,1).
	\end{align}
	The target velocity is $u_t=z_1-z_0$. Therefore, the skill-conditioned flow matching loss is:
	\begin{align}
		\label{eq:objective_velocity}
		\mathcal{L}_{\rm FM}^{\rm skill}(\phi)=\mathbb{E}_{c\sim \pi_\theta(\cdot|p_{\rm ext},\{\tau_i\}_{i=1}^G),\tau_0\sim p_0,\tau_1\sim p_1,t\sim\mathcal{U}(0,1)}\left[\left\|v_\phi(z_t,c,t)-(z_1-z_0)\right\|^2\right].
	\end{align}
	\begin{remark}
		The learned velocity field specifies how each trajectory representation should be transported toward its skill-conditioned counterpart (see \cref{fig:velocity}). More importantly, by learning a continuous transformation from a finite set of sampled trajectories, the velocity field generalizes the skill-induced behavioral change to the broader trajectory-representation space. As a result, the evolved trajectory representations produced after one transformation step can still be fed into the same velocity field for further evolution, even though they may lie outside the originally sampled trajectories. This allows us to trace how a trajectory would be progressively transformed by the skill and thereby estimate its eventual behavioral outcome.
	\end{remark}
	
	\subsection{Evaluation of Extracted Skills}
	Once we obtain the learned skill-induced velocity field, we can derive the trajectory representation distribution evolved from $p(z)$ via an operator $\mathcal{F}_c:\mathcal{P}(\mathcal{Z})\rightarrow\mathcal{P}(\mathcal{Z})$, where $\mathcal{P}(\mathcal{Z})$ is the space of probability distributions over trajectory representation, defined as:
	\begin{align}
		\mathcal{F}_c(p)(z')=\int_{\mathcal{Z}}\delta\!\left(z'-\Phi_c(z)\right)p(z)\,dz,\quad\Phi_c(z_0)=z_0+\int_0^1 v_\phi(z_t,c,t)\,dt,
	\end{align}
	where $\delta(\cdot)$ denotes the Dirac delta function centered at a trajectory representation.
	
	To represent the eventual behavioral outcome induced by the skill, where further conditioning on the skill no longer changes the trajectory distribution, we consider the stationary trajectory distribution, denoted by $p^*(z)$, which satisfies:
	\begin{align}
		p^*(z)=\mathcal{F}_c(p^*(z)).
	\end{align}
	To obtain this stationary distribution, we iteratively apply $\mathcal{F}_c$ via the velocity field to simulate the evolution process. Specifically, given a set of trajectories sampled from the current policy $\{\tau_i\}_{i=1}^G$, we first encode them into the same representation space used in training velocity field and construct the initial distribution $p_{\rm init}$:
	\begin{align}
		z_i^0=E_\psi(\tau_i),\quad p_{\rm init}=\frac{1}{G}\sum\nolimits_{i=1}^G\delta(z=z_i^0).
	\end{align}
	Starting from each initial representation $z_i^0$, we evolve it through the learned skill-induced velocity field. Specifically, at the $j$-th evolution step, the representation of trajectory $\tau_i$ is updated by:
	\begin{align}
		z_{i}^{j}(c)=z_{i}^{j-1}(c)+\int_{0}^{1}v_\phi(z_{i,t}^{j-1},c,t)\,dt,
	\end{align}
	where $z_{i,t}^{j-1}$ denotes the intermediate ODE state initialized from $z_i^{j-1}(c)$. We repeat this process until the difference between two consecutive evolution steps becomes sufficiently small:
	\begin{align}
		\left\|z_i^j(c)-z_i^{j-1}(c)\right\|_2 \leq \epsilon_0,
	\end{align}
	where $\epsilon_0$ is a predefined convergence threshold. The converged representation is regarded as the final evolved trajectory representation, denoted as $z_i^{\rm evo}(c)$. Therefore, the evolved trajectory-representation distribution is constructed by the the evolved trajectories, denoted as:
	\begin{align}
		q_{\rm evo}(z)=\frac{1}{G}\sum\nolimits_{i=1}^{G}\delta(z=z_i^{\rm evo}(c)).
	\end{align}
	We next construct the target distribution to evaluate this evolved distribution. Our key insight is that agentic self-evolution is fundamentally the process of \emph{training the agentic model to correct its trajectory}, where low-reward behaviors should be progressively transformed toward desirable high-reward behaviors. Therefore, we construct the target distribution via reweighting agent's sampled rollouts, where trajectories with higher reward will be assigned higher weights. To be specific, the reweighting parameter is defined as:
	\begin{align}
		\label{eq:weight}
		\omega_i^{\rm tar}=\frac{\exp(\beta\hat{A}_i)}{\sum_{j=1}^{G}\exp(\beta\hat{A}_j)},
	\end{align}
	where $\hat{A}_i$ is the group-normalized advantage of each trajectory, defined as:
	\begin{align}
		\hat{A}_i=\frac{R_i-{\rm mean}(\{R(\tau_i)\}_{i=1}^G)}{{\rm std}(\{R(\tau_i)\}_{i=1}^G)+\epsilon_1}.
	\end{align}
	\begin{proposition}
		The reweighting parameter in \cref{eq:weight} is the solution to the following KL-regularized problem:
		\begin{align}
			p_{\rm tar}(z)=\sum_{i=1}^{G}w_i^{\rm tar}\delta(z=z_i^0),\qquad\omega^{\rm tar}=\arg\max_{\omega}\left\{\sum_{i=1}^{G}\omega_i\hat{A}_i-\frac{1}{\beta}D_{\rm KL}\left(p_{\rm tar}\|p_{\rm init}\right)\right\}.
		\end{align}
	\end{proposition}
	\begin{remark}
		We present the detailed derivation in \cref{prop:kl_regularized_target}. By balancing the maximization of expected group-normalized advantage and the constraint on distributional deviation from the initial data, this objective yields a soft target distribution that enables a gradual correction process and stable policy improvement (see impact of $\beta$ in \cref{sec:beta}).
	\end{remark}
	
	Finally, we introduce the evolution-aware skill reward, which quantifies the distance from the target distribution to the skill-evolved distribution:
	\begin{align}
		\label{eq:evaluation_skill_extraction}
		R_{\rm skill}(c)=-\mathcal{D}_{\rm W}(p_{\rm tar}(z),q_{\rm evo}(z)).
	\end{align}
	Here, we use Wasserstein distance $\mathcal{D}_{\rm W}$, which measures the optimal transport cost required to transform one trajectory distribution into another, which can be interpreted as the remaining effort needed to align the evolved trajectory distribution with the desired target distribution. In our formulation, a skill is considered effective if it can drive the current trajectory distribution closer to the target through skill-induced evolution. Consequently, a more effective skill leaves a smaller distributional discrepancy, resulting in a lower Wasserstein distance and a higher skill reward.
	\begin{remark}
		This reward evaluates a skill from the perspective of policy evolution. Specifically, it measures how well the evolved trajectory distribution induced by the skill approaches the self-improved target distribution: a skill receives a high reward only when its induced behavioral change can be integrated toward a desirable trajectory distribution. Importantly, the reward is evaluated directly on the quality of the evolved distribution $q_{\rm evo}(z)$ rather than on the performance improvement relative to the current policy. Since $q_{\rm evo}(z)$ is obtained through long-term evolution under the skill-induced transformation, artificially degrading the current policy cannot directly create a larger performance gap and thereby increase the skill reward. Therefore, the skill instead induces an evolved trajectory distribution that is genuinely closer to the desirable target distribution. With this skill reward, the gradient conflict can be reduced (as shown in \cref{fig:misalign_2}).
	\end{remark}
	\subsection{Skill-Policy Co-Evolution}
	\label{sec:skill_policy_coevolution}
	
	Based on the introduced evaluation of skills, we propose a skill-policy co-evolution algorithm that alternates between skill extraction optimization and policy optimization.
	
	In skill extraction optimization, the objective is to maximize the skill extraction reward in \cref{eq:evaluation_skill_extraction}:
	\begin{align}
		\max_{\theta}J_{\rm skill}(\theta)=\mathbb{E}_{c\sim \pi_\theta(\cdot|p_{\rm ext},\{\tau_i\}_{i=1}^{G})}\left[R_{\rm skill}(c)\right].
	\end{align}
	In practice, we optimize this skill extraction objective with GRPO, where we sample $M$ skills and define the training objective as:
	\begin{align}
		\label{eq:objective_skill}
		\mathcal{L}_{\rm skill}(\theta)=-\frac{1}{M}\sum_{m=1}^{M}\frac{1}{|c_m|}\sum_{l=1}^{|c_m|}\min\left(\rho_{m,l}(\theta)\hat{A}_{m,l}^{\rm skill},{\rm clip}\left(\rho_{m,l}(\theta),1-\epsilon_{\rm clip},1+\epsilon_{\rm clip}\right)\hat{A}_{m,l}^{\rm skill}\right),
	\end{align}
	where the advantage and importance weight are defined as:
	\begin{align}
		\hat{A}_{m,l}^{\rm skill}=\frac{R_{\rm skill}(c_m)-{\rm mean}(\{R_{\rm skill}(c_j)\}_{j=1}^{M})}{{\rm std}(\{R_{\rm skill}(c_j)\}_{j=1}^{M})+\epsilon},\quad\rho_{m,l}(\theta)=\frac{\pi_\theta(c_{m,l}|p_{\rm ext},\{\tau_i\}_{i=1}^{G},c_{m,<l})}{\pi_{\theta_{\rm old}}(c_{m,l}|p_{\rm ext},\{\tau_i\}_{i=1}^{G},c_{m,<l})}.
	\end{align}
	After the training of skill extraction, we use the extracted skills to improve the policy through distillation. Specifically, we apply the policy distillation objective in \cref{eq:distill} to internalize the behavior induced by the external skill into the base policy. Repeating skill extraction training and policy distillation forms a co-evolution loop, where the skill extractor becomes better at generating useful skills and the policy becomes better at solving tasks. Overall, we name our proposed algorithm \alg{}, with its pseudocode detailed in \cref{alg:skill_policy_coevolution}.
	
	\section{Experiment}
	\label{sec:experiment}
	In this section, we conduct experiments to evaluate the performance of \alg{} by answering the following questions:
	\begin{itemize}[leftmargin=*,itemsep=-3pt,topsep=-3pt]
		\item How does \alg{} perform compare to existing self-evolving baselines and models across various benchmarks?
		\item How effective is the model in summarizing reusable reasoning skills from sampled trajectories?
		\item What are the effects of key parameters and components?
		\item How does the model actively learn from environment interaction?
	\end{itemize}
	
	\subsection{Experiment Setup}
	\paragraph{Environments.} We run experiments with $5$ domains including $9$ benchmarks:
	\textbf{1) Science Reasoning}, including GPQA~\citep{rein2023gpqa} and AIME26~\citep{maa_aime_2026}.
	\textbf{2) Code Reasoning}, including SWE-Bench~\citep{jimenez2024swe} and LiveCodeBench~\citep{jain2025livecodebench}.
	\textbf{3) Agentic Reasoning}, including ALFWorld~\citep{shridhar2021alfworld} and GAIA~\citep{mialon2024gaia}.
	\textbf{4) GUI Reasoning}, including AndroidWorld~\citep{rawles2025androidworld} and OSWorld~\citep{xie2024osworld}.
	\textbf{5) Real-world Reasoning}, EdgeBench~\citep{zhu2026edgebench}.
	Detailed description on environments can be found in \cref{sec:environments}.
	
	\paragraph{Baselines.} We evaluate our method against six strong baseline methods:
	\textbf{1)} \textrm{GRPO}~\citep{shao2024deepseekmath} optimizes LLM policies by computing relative advantages within trajectory groups without training a critic.
	\textbf{2)} \textrm{ReSkill}~\citep{he2026reskill} generates new skills from interaction to adapt the skill repertoire to the evolving policy.
	\textbf{3)} \textrm{Skill-SD}~\citep{wang2026skill} summarizes completed trajectories into natural-language skills for internalization.
	\textbf{4)} \textrm{SDAR}~\citep{lu2026self} a verifier-guided agent optimization method that combines GRPO with gated self-distillation.
	\textbf{5)} \textrm{OPID}~\citep{yang2026opid} extracts episode- and step-level skills from on-policy trajectories and converts their guidance into self-distillation signals.
	\textbf{6)} \textrm{SEED}~\citep{wu2026seed} converts on-policy trajectories into hindsight skills and jointly optimizes their skill-conditioned distillation signals.
	
	\paragraph{Reproducibility.} All details of our experiments are provided in \cref{sec:implementation} in terms of the tasks, network architectures, hyperparameters, etc. We conduct experiments on different model size suitable for real-world deployment, which are Qwen3.5~\citep{qwen3.5} with $5$ model sizes (2B, 4B, 9B, 35B-A3B, and 397B-A17B). Model training employs VeRL~\citep{sheng2025hybridflow} and the sampling temperature is set to $1$, with a maximum generation length of $81920$ tokens. All the experiments are run on Ubuntu 22.04.4 LTS with NVIDIA H800 GPUs.
	
	\begin{table*}[t]
		\centering
		\vspace{-1em}
		\caption{Comparison of frontier agents on EdgeBench across six real-world environment-learning domains. The \colorbox{purple!20}{best} and \colorbox{blue!10}{second-best} results are highlighted.}
		\label{tab:edgebench}
		\resizebox{0.95\textwidth}{!}{
			\begin{tabular}{
					C{4.2cm}
					*{6}{C{1.45cm}}
				}
				\toprule
				\multirow{2}{*}{Model} &
				\multicolumn{6}{c}{EdgeBench Category Scores (51 tasks)} \\
				\cmidrule(lr){2-7}
				& Scientific & Systems & Optimization & Knowledge & Math & Games \\
				\midrule
				Opus 4.8~\citep{anthropic2026claudeopus48systemcard} & 23.3 & \cellcolor{blue!10}{53.4} & \cellcolor{blue!10}{28.9} & 27.8 & \cellcolor{blue!10}{22.7} & \cellcolor{blue!10}{31.1} \\
				GPT-5.5~\citep{openai2026gpt55systemcard}         & \cellcolor{blue!10}{26.4} & 47.5 & 27.5 & \cellcolor{blue!10}{31.0} & \cellcolor{blue!10}{22.7} & 24.8 \\
				GPT-5.4~\citep{openai2026gpt54thinkingsystemcard}        & 22.7 & 40.0 & 25.8 & 27.1 & 5.1 & 21.0 \\
				GLM-5.1~\citep{zai2026glm51}         & 19.9 & 32.6 & 21.2 & 21.3 & 5.9 & 20.1 \\
				DS-V4~\citep{deepseekai2026deepseekv4} & 20.6 & 28.0 & 16.5 & 24.8 & 4.4 & 9.6 \\
				Qwen3.5-397B    & 8.4  & 16.8 & 5.7  & 12.1 & 7.6  & 6.9  \\
				\alg{} (397B) @2h  & 19.6 & 40.5 & 20.8 & 26.4 & 15.6 & 23.1 \\
				\alg{} (397B) @12h   & \cellcolor{purple!20}{\textbf{38.3}\rlap{\textcolor{green!60!black}{\scriptsize$^{+11.9}$}}} & \cellcolor{purple!20}{\textbf{65.5}\rlap{\textcolor{green!60!black}{\scriptsize$^{+12.1}$}}} & \cellcolor{purple!20}{\textbf{42.4}\rlap{\textcolor{green!60!black}{\scriptsize$^{+13.5}$}}} & \cellcolor{purple!20}{\textbf{48.0}\rlap{\textcolor{green!60!black}{\scriptsize$^{+17.0}$}}} & \cellcolor{purple!20}{\textbf{37.0}\rlap{\textcolor{green!60!black}{\scriptsize$^{+14.3}$}}} & \cellcolor{purple!20}{\textbf{43.0}\rlap{\textcolor{green!60!black}{\scriptsize$^{+11.9}$}}} \\
				\bottomrule
			\end{tabular}
		}
	\end{table*}
	\begin{figure}[t]
		\centering
		\vspace{-1em}
		\includegraphics[width=0.95\linewidth]{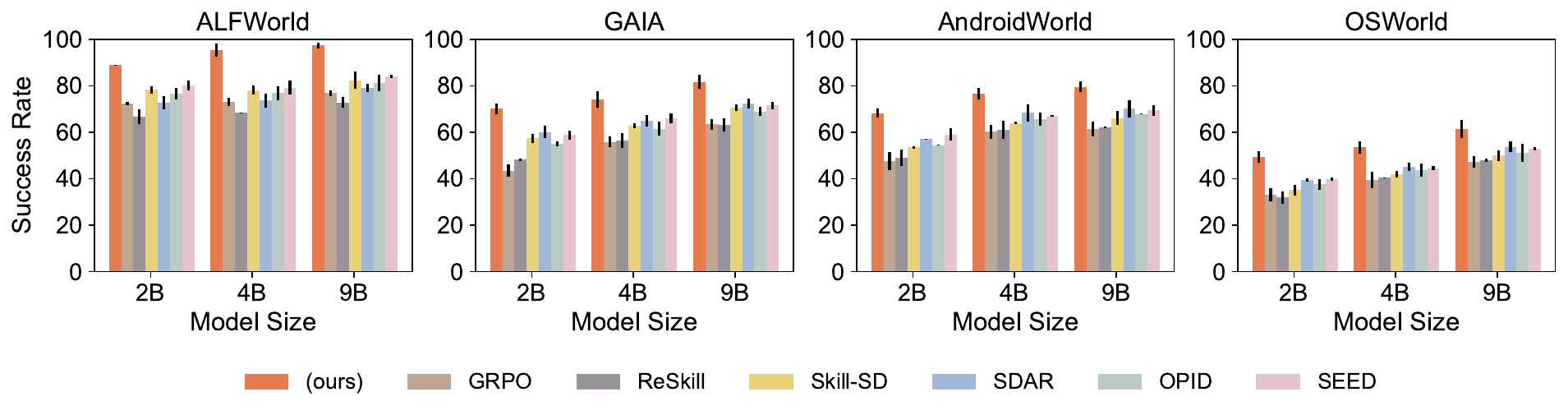}
		\vspace{-1.5em}
		\caption{Performance with varying model size. \alg{} exhibits higher performance, demonstrating the effectiveness of skill-policy co-evolution compared to existing methods.}
		\vspace{-1.5em}
		\label{fig:performance}
	\end{figure}
	\subsection{Experiment Results}
	\paragraph{Comparative Results}
	To answer the first question, we compare \alg{} with all baselines across $9$ benchmarks and $5$ model scales. Selected results are presented in \cref{fig:performance,tab:edgebench}, with the full comparison reported in \cref{tab:reasoning_full_results,tab:edgebench_results,fig:performance_1,fig:performance_2,,fig:performance_3,fig:performance_4,fig:curve_1,fig:curve_2}. We find that \alg{} consistently outperforms the baselines across all $9$ benchmarks, often by substantial margins, while sustaining continuous improvement throughout training rather than plateauing after initial gains. Notably, \alg{} exhibits consistent evolution gains across models of different scales, which is the first self-evolution method to scale up to 397B to the best of our knowledge, demonstrating that our approach can effectively scale with the underlying model capacity. \textrm{Skill-SD} utilizes a prompting strategy to extract skills for distillation, but the extracted skills are not informative for evolution due to the model's limited skill extraction capability. In contrast, \textrm{SEED} first collects training data to equip the model with the ability to extract reusable skills, and then distills the behavioral effects of these skills into the policy. However, it separates skill training and policy optimization, where the skills become less informative as the policy improves, slowing down the evolution process. Compared with both, \alg{} simultaneously evolves skill extraction and policy evolution by evaluating candidate skills according to their effects on future policy improvement, thereby continuously providing evolution-aware learning signals and maintaining skill--policy alignment throughout training.
	
	\paragraph{Skill Extraction Capability}
	To answer the second question, we track the skill extraction metric throughout training in \cref{fig:skill_1,fig:skill_2}. The quality of skills extracted by baseline methods rapidly decreases toward zero or negative values as their policies improve, indicating that agents' skill extraction efficiency becomes gradually redundant and misaligned with evolving policy. In contrast, \alg{} maintains a consistently positive skill metric across model scales and benchmarks, showing that it continues to extract skills capable of inducing beneficial behavioral changes. In addition, the gradient distributions in \cref{fig:misalign_1,fig:misalign_2} further show that naive skill extraction training method shifts toward negative cosine similarity, whereas \alg{} preserves a substantial positively aligned skill-policy update. These observations demonstrate that evolution-aware skill evaluation effectively alleviates skill-policy misalignment.
	
	\paragraph{Visualization of Velocity Field}
	To better understand how an extracted skill affects subsequent policy evolution, we visualize the learned velocity field in the trajectory-representation space. As illustrated in \cref{fig:velocity}, the results show that the learned velocity field captures both the direction and magnitude of the skill-induced distributional shift, effectively reflecting how different skills transform agent trajectories with limited training data. This visualization provides an intuitive explanation for why the proposed skill reward can anticipate multi-round evolution without repeatedly sampling complete trajectories from the environment. Therefore, it provides a reliable representation of each skill’s behavioral effect and can be subsequently used to evaluate skill quality.
	
	\paragraph{Ablation Studies}
	To answer the third question, we assess the effect of key components by ablating them on all benchmarks under the same setting. 1) \emph{skill extraction training} (w/o skill reward). 2) \emph{evolution-aware skill reward} (w/o velocity). As illustrated in \cref{fig:ablation_1,fig:ablation_2}, removing \emph{skill extraction training} causes the agent’s skill extraction capability to gradually degrade during policy optimization. Consequently, the quality of the extracted skills progressively decreases, providing increasingly weak and uninformative guidance for policy optimization and thereby diminishing subsequent policy improvement. Without \emph{evolution-aware skill reward}, the agent is trained using the intuitive reward based on immediate skill-conditioned gains. This objective induces increasingly conflicting gradients between skill extraction and policy optimization: skill extraction favors skills that produce large immediate policy changes, whereas policy internalization reduces the policy’s dependence on these skills. This gradient misalignment prevents the two objectives from improving jointly and leads to unstable long-term self-evolution. In contrast, \alg{} maintains the quality of extracted skills and aligns skill extraction with policy optimization, enabling sustained performance improvement throughout training.
	
	\paragraph{Environment Learning Capability}
	To answer the fourth question, we evaluate the environment learning capability of the trained agent on EdgeBench. During inference, the agent continuously interacts with the environment, and its performance is measured under different interaction time. This setting examines whether the agent can learn from accumulated interaction trajectories, rather than relying solely on the knowledge acquired during training.
	As shown in \cref{tab:interction_time,tab:domain_interaction_time,fig:infer_curve}, the performance of \alg{} consistently improves with longer interaction time, demonstrating that it can summarize newly acquired experience into reusable skills and use them to improve subsequent decisions. In contrast, baseline methods exhibit weaker improvement or plateau earlier. These results show that \alg{} retains an effective environment learning capability during inference, enabling continuous adaptation through interaction.
	
	\section{Conclusion and Limitation}
	
	In this paper, we propose a novel agentic self-evolution method that extracts and internalizes reusable skills from agent's interaction with the environment, aiming to consistently enhance agent's decision-making capability. By modeling skill-induced trajectory distribution velocity field and characterizing the utility of extracted skill in policy evolution, \alg{} enables agents to sustain continual self-evolution without prematurely plateauing. Extensive experiments corroborate the effectiveness of \alg{} in maintaining skill extraction quality and achieving sustained performance gains across diverse environments. A limitation of \alg{} lies in the need to learn a velocity field with strong generalization beyond the sampled trajectories, which is crucial for reliably simulating long-term skill-induced evolution but can be challenging in complex and highly diverse trajectory spaces.
	
	\clearpage
	
	\section*{AI use statement}
	We use large language models (LLMs) as an assistive tool for polishing the writing, monitoring the process of experiments, and providing feedback on experiments. All content generated by LLMs was carefully reviewed, verified, and, where necessary, revised by the authors. The authors take full responsibility for the correctness and integrity of the final manuscript.
	
	\section*{Reproducibility statement}
	The full algorithmic details of \alg{} are presented in the main paper, with additional implementation details and hyperparameter settings included in \cref{sec:experiment}. For theoretical results, we include complete proofs in \cref{sec:targer_distribution}.
	
	\bibliography{ref}
	\bibliographystyle{iclr2027_conference}
	
	\appendix
	\newpage
	\section{Construction of Target Distribution}
	\label{sec:targer_distribution}
	\begin{proposition}[KL-Regularized Target Distribution]
		\label{prop:kl_regularized_target}
		Let $p_{\rm init}(\tau_i)=1/G$ denote the initial distribution over the sampled trajectory group, and $p_\omega(\tau_i)=\omega_i$ denote the reweighted distribution. Then $\omega$ is the unique solution to:
		\begin{align}
			\omega^{\rm tar}=\arg\max_{\omega}\left\{\sum_{i=1}^{G}\omega_i\hat{A}_i-\frac{1}{\beta}D_{\rm KL}\left(p_\omega\|p_{\rm init}\right)\right\}.
		\end{align}
	\end{proposition}
	\begin{proof}
		The Lagrangian is
		\begin{align}
			\mathcal{L}(\omega,\lambda)=\sum_{i=1}^{G}\omega_i\hat{A}_i-\frac{1}{\beta}\sum_{i=1}^{G}\omega_i\log\frac{\omega_i}{1/G}+\lambda\left(\sum_{i=1}^{G}\omega_i-1\right).
		\end{align}
		Taking derivative with respect to $\omega_i$ gives
		\begin{align}
			\hat{A}_i-\frac{1}{\beta}\left(\log \omega_i + 1+\log G\right)+\lambda=0.
		\end{align}
		Therefore, we have
		\begin{align}
			\omega^{\rm tar}_i \propto \exp(\beta \hat{A}_i).
		\end{align}
		After normalization, the optimal solution is
		\begin{align}
			\omega^{\rm tar}_i=\frac{\exp(\beta\hat{A}_i)}{\sum_{j=1}^{G}\exp(\beta\hat{A}_j)}.
		\end{align}
		Hence, we complete the proof.
	\end{proof}

	\clearpage
	\section{Experiment Setup}
	\subsection{Environments}
	\label{sec:environments}
	We evaluate our method on five areas with 9 benchmarks, which are widely used in prior studies. We elaborate on what follows.
	\begin{itemize}[leftmargin=*,itemsep=0pt,topsep=0pt]
		\item \textbf{GPQA}~\cite{rein2023gpqa}, a benchmark of graduate-level multiple-choice science questions that assesses deep domain knowledge and reasoning under uncertainty.
		\item \textbf{AIME26}~\cite{maa_aime_2026}, a benchmark of challenging mathematical problems from the 2026 American Invitational Mathematics Examination (AIME), designed to evaluate advanced mathematical reasoning and problem-solving ability.
		\item \textbf{SWE-Bench}~\cite{jimenez2024swe}, a benchmark of real-world GitHub issues from open-source repositories, where agents are required to understand codebases and generate patches that resolve the specified issues.
		\item \textbf{LiveCodeBench}~\cite{jain2025livecodebench}, a contamination-free benchmark of recently released competitive programming problems that evaluates code generation, execution, and reasoning across diverse programming tasks.
		\item \textbf{ALFWorld}~\cite{shridhar2021alfworld}, a text-based embodied environment featuring household tasks, where agents navigate and interact with objects via natural language commands.
		\item \textbf{GAIA}~\cite{mialon2024gaia}, a benchmark of real-world question answering tasks that integrate knowledge retrieval, reasoning, and multi-step tool use.
		\item \textbf{AndroidWorld}~\cite{rawles2025androidworld}, an environment with $116$ dynamic tasks across $20$ real-world Android apps, designed to evaluate mobile agents’ capabilities in app navigation and system-level control.
		\item \textbf{OSWorld}~\cite{xie2024osworld}, a large-scale web benchmark with $369$ tasks that span real-world web and desktop applications, requiring long-horizon planning and multi-window tool coordination.
		\item \textbf{EdgeBench}~\cite{zhu2026edgebench}, a multi-domain benchmark designed to evaluate agents’ environment-learning and adaptive decision-making capabilities across diverse real-world edge scenarios.
	\end{itemize}
	
	\subsection{Baselines}
	We test our method against six baselines. We implement them based on their publicly available implementations.
	\begin{itemize}[leftmargin=*,itemsep=0pt,topsep=0pt]
		\item Group Relative Policy Optimization (\textrm{GRPO})~\cite{shao2024deepseekmath}, a group-based, critic-free reinforcement learning method that estimates advantages over trajectory groups, providing stable optimization for reasoning-oriented LLM training.
		\item Reconciling Skill Creation (\textrm{ReSkill})~\cite{he2026reskill}, a self-evolving framework that continually generates new skills from interaction trajectories and updates the skill repertoire to adapt to the evolving policy.
		\item Skill Self-Distillation (\textrm{Skill-SD})~\cite{wang2026skill}, a method that adapts self-distillation to multi-turn agent tasks, where completed trajectories are summarized into compact natural-language skills and the student internalizes the teacher-side guidance rather than relying on the skill at test time.
		\item Self-Distillation Agent Reinforcement (\textrm{SDAR})~\cite{lu2026self}, a method that keeps verifier-driven GRPO as the primary optimization backbone and adds a separately gated self-distillation objective for multi-turn agents.
		\item Offline Policy Improvement with Distillation (\textrm{OPID})~\cite{yang2026opid},  a framework that extracts episode- and step-level skill supervision directly from completed on-policy trajectories.
		\item Self-Evolving On-Policy Distillation (\textrm{SEED})~\cite{wu2026seed}, a method that extracts hindsight skills from completed on-policy trajectories and converts their effects on action probabilities into dense token-level supervision jointly optimized with outcome-based reinforcement learning.
	\end{itemize}
	
	\clearpage
	\subsection{Implementation Details}
	\label{sec:implementation}
	We provide detailed hyperparameter settings in \cref{tab:hyperparameter}.
	\begin{table*}[h]
		\centering
		\caption{Hyperparameter settings of \alg{}. Unless otherwise stated, these settings are shared across benchmarks.}
		\label{tab:hyperparameter}
		\begin{tabular}{lll}
			\toprule
			Component & Hyperparameter & Value \\
			\midrule
			\multicolumn{3}{l}{\textit{Policy training and skill extraction}} \\
			\midrule
			& Total self-evolution iterations & 150 \\
			& Skill and policy updates per evolution iteration & 50 \\
			& Trajectory group size $G$ & 16 \\
			& Number of candidate skills $M$ & 8 \\
			& Sampling temperature & 1.0 \\
			& Maximum generation length & 81,920 tokens \\
			& Policy optimizer & AdamW \\
			& Policy learning rate & $1\times10^{-6}$ \\
			& GRPO clipping coefficient $\epsilon_{\rm clip}$ & 0.2 \\
			& KL coefficient $\lambda$ & 0.01 \\
			& Gradient clipping norm & 1.0 \\
			\midrule
			\multicolumn{3}{l}{\textit{Trajectory representations}} \\
			\midrule
			& Trajectory encoder $E_\psi$ & T5 \\
			& Trajectory representation dimension $d_z$ & 1024 \\
			& Representation normalization & $\ell_2$ normalization \\
			\midrule
			\multicolumn{3}{l}{\textit{Skill-induced velocity field $v_\phi$}} \\
			\midrule
			& Backbone & FLUX-style MMDiT \\
			& Number of parameters & 1.3B \\
			& Optimizer & AdamW \\
			& Learning rate & $2\times10^{-5}$ \\
			& AdamW $\beta_1,\beta_2$ & $(0.9, 0.95)$ \\
			& Weight decay & 0.05 \\
			& Gradient clipping norm & 1.0 \\
			& Flow-matching batch size & 16 trajectory pairs \\
			& Velocity updates per evolution iteration & 50 \\
			\midrule
			\multicolumn{3}{l}{\textit{Evolution-aware skill evaluation}} \\
			\midrule
			& Reweighting parameter $\beta$ & 5.0 \\
			& Distribution distance & Sinkhorn Wasserstein distance \\
			& ODE solver & Fourth-order Runge--Kutta \\
			& ODE integration steps & 20 \\
			& Convergence threshold $\epsilon_0$ & $1\times10^{-2}$ \\
			\bottomrule
		\end{tabular}
	\end{table*}
	
	We implement our code using Pytorch 2.8.0, built upon the open-source framework of verl~\cite{sheng2024hybridflow}, provided at \url{https://github.com/volcengine/verl}. All the experiments are run on Ubuntu 22.04.4 LTS with NVIDIA H800 GPUs.
	
	\clearpage
	\subsection{Pseudocode}
	We present the Pseudocode of \alg{} in \cref{alg:skill_policy_coevolution}.
	\begin{algorithm}[h]
		\caption{Skill-Policy Co-Evolution}
		\label{alg:skill_policy_coevolution}
		\begin{algorithmic}[1]
			\STATE Initialize policy $\pi_\theta$, trajectory encoder $E_\psi$, and velocity field $v_\phi$.
			\FOR{each iteration}
			\STATE \emph{\# Phase 1: Velocity Field Training}
			\FOR{each training iteration}
			\STATE Rollout trajectories $\{\tau_i\}_{i=1}^{G}\sim \pi_\theta$.
			\STATE Sample skill $c$ via \cref{eq:context_generation} and construct the skill-conditioned policy.
			\STATE Sample trajectory pair $(\tau_0,\tau_1)$ and optimize the velocity field $v_\phi$ via \cref{eq:objective_velocity}.
			\ENDFOR
			\STATE \emph{\# Phase 2: Skill Extraction Training}
			\FOR{each training iteration}
			\STATE Rollout trajectories $\{\tau_i\}_{i=1}^{G}\sim \pi_\theta$ and compute rewards $\{R_i\}_{i=1}^{G}$.
			\STATE Sample $M$ skills $\{c\}_{i=1}^M$ via \cref{eq:context_generation} and compute the skill reward $R_{\rm skill}$ via \cref{eq:evaluation_skill_extraction}.
			\STATE Update the skill extraction process $\pi_\theta$ by minimizing $\mathcal{L}_{\rm skill}(\theta)$ in \cref{eq:objective_skill}.
			\ENDFOR
			\STATE \emph{\# Phase 3: Policy Optimization}
			\FOR{each training iteration}
			\STATE Rollout trajectories $\{\tau_i\}_{i=1}^{G}\sim \pi_\theta$.
			\STATE Generate skill via \cref{eq:context_generation} and construct teacher policies $\pi_{\theta}(\cdot|s,c)$.
			\STATE Update the policy by distilling the skill-conditioned teacher behavior using \cref{eq:distill}.
			\ENDFOR
			\ENDFOR
		\end{algorithmic}
	\end{algorithm}
	
	\clearpage
	\subsection{Instruction Template}
	\label{sec:instruction_templates}
	The instruction template for skill extraction consists of two components: \emph{system prompt} in \cref{fig:skill_instruction} and \emph{basic prompt} in \cref{fig:skill_basic_prompt}. The system prompt contains all fixed instructions for skill extraction, specifying how the agent should analyze trajectories, identify key success or failure patterns, filter noisy feedback, abstract reusable decision rules, and format the final skill. The basic prompt only provides task-specific input fields, including the task goal, visited states, executed actions, observations, and environmental feedback. It contains no additional instructions, so that the skill extraction behavior is consistently governed by the fixed system prompt across different tasks.
	\begin{figure}[h]
		\centering
		\begin{tcolorbox}[
			colback=gray!5!white,
			colframe=gray!75!black,
			title={\textbf{System Prompt for Skill Extraction}},
			fonttitle=\bfseries\color{white},
			coltitle=white,
			colbacktitle=gray!75!black,
			width=\textwidth,
			left=2mm,
			right=2mm,
			top=2mm,
			bottom=2mm
			]
			\small
			You are a skill extraction module. Given the task
			goal, the agent's trajectory, the executed actions, the observations, and the
			environment feedback, your goal is to extract a reusable skill that can help
			the agent avoid similar mistakes and improve future decision making.
			
			The extracted skill should not simply repeat the final answer or copy the
			environment feedback. Instead, it should summarize the underlying principle,
			decision rule, or correction strategy that explains why the previous behavior
			succeeded or failed. The skill should be general enough to transfer to similar
			tasks, but specific enough to guide the agent's next action.
			
			When extracting the skill, follow these requirements:
			\begin{itemize}[leftmargin=*,itemsep=0pt,topsep=0pt]
				\item Identify the key mistake, bottleneck, or useful pattern in the trajectory.
				\item Ignore noisy, redundant, or task-irrelevant information in the feedback.
				\item Explain what the agent should pay attention to in similar future states.
				\item Provide an actionable correction strategy rather than a task-specific answer.
				\item Keep the skill concise, reusable, and suitable to be used as additional context.
			\end{itemize}
			
			The reasoning process and the extracted skill must be enclosed within
			\texttt{<think>} \texttt{</think>} and
			\texttt{<skill>} \texttt{</skill>} tags respectively.
			
			\medskip
			\textbf{Output Format:}
			\begin{verbatim}
				<think>
				Analyze the trajectory and feedback. Identify the core reason for 
				success or failure, remove irrelevant information, and derive a 
				reusable decision rule.
				</think>
				
				<skill>
				A concise reusable skill that can guide future decisions.
				</skill>
			\end{verbatim}
			
		\end{tcolorbox}
		\caption{System prompt template for extracting reusable skills from agent trajectories.}
		\label{fig:skill_instruction}
	\end{figure}
	
	\begin{figure}[h]
		\centering
		\begin{tcolorbox}[
			colback=gray!5!white,
			colframe=gray!75!black,
			title={\textbf{Basic Prompt for Skill Extraction}},
			fonttitle=\bfseries\color{white},
			coltitle=white,
			colbacktitle=gray!75!black,
			width=\textwidth,
			left=2mm,
			right=2mm,
			top=2mm,
			bottom=2mm
			]
			\small
			You are a skill extraction agent. Your role is to analyze the agent's
			interaction experience and extract a reusable skill that can help improve
			future decision making.
			
			\medskip
			
			\textbf{Task Goal:}
			\begin{verbatim}
				{TASK_GOAL}
			\end{verbatim}
			\vspace{-1em}
			\textbf{Interaction Trajectory:}
			\begin{verbatim}
				{TRAJECTORY}
			\end{verbatim}
			\vspace{-1em}
			\textbf{Skill Example:}
			\begin{verbatim}
				{Skill.md}
			\end{verbatim}
			\vspace{-1em}
		\end{tcolorbox}
		\caption{Basic prompt template defining the role and input fields of the skill extraction agent.}
		\label{fig:skill_basic_prompt}
	\end{figure}
	
	\clearpage
	The instruction templates consist of three components: \emph{system prompt} in \cref{fig:system_prompt_instruction}, \emph{basic prompt} in \cref{fig:basic_prompt}, and \emph{action guidance} in \cref{fig:action_guidance}. The system prompt specifies the high-level cognitive process that the agent should follow, including how it reasons about the environment, conducts exploration, and maintains intermediate memory. This prompt will be input in system prompt of instruction-tuned models and remains fixed across different tasks. The basic prompt defines the agent’s role and capabilities, describing what it means to act as an agent in the given environment. It also includes the set of valid operations for agents. The action guidance contains the task goal, detailed semantics of each action, and illustrative usage examples. We take the prompts of AndroidWorld as an example.
	\begin{figure}[h]
		\centering
		\begin{tcolorbox}[
			colback=gray!5!white,
			colframe=gray!75!black,
			title={\textbf{System Prompt for Instruction-Tuned Model}},
			fonttitle=\bfseries\color{white},
			coltitle=white,
			colbacktitle=gray!75!black,
			width=\textwidth,
			left=2mm,
			right=2mm,
			top=2mm,
			bottom=2mm
			]
			\small
			Now output an action from the action list in the correct JSON format, following
			the reason why you do that.
			During thinking, you can explore the current page by executing possible actions
			and memorize the pages you have explored.
			
			The reasoning process and the action are enclosed within
			\texttt{<think>} \texttt{</think>} and
			\texttt{<action>} \texttt{</action>} tags respectively.
			
			\medskip
			\textbf{Example:}
			\begin{verbatim}
				<think> This is the reasoning process. </think>
				<action> The final action is \boxed{action here} </action>
			\end{verbatim}
			
			In the last part of the action, the final exact action must be enclosed within
			\texttt{\textbackslash boxed\{\}} with the action format.
		\end{tcolorbox}
		\caption{System prompt template specifying the reasoning and action generation protocol.}
		\label{fig:system_prompt_instruction}
	\end{figure}
	\begin{figure}[h]
		\centering
		\begin{tcolorbox}[
			colback=gray!5!white,
			colframe=gray!75!black,
			title={\textbf{Basic Prompt for Instruction-Tuned Model}},
			fonttitle=\bfseries\color{white},
			coltitle=white,
			colbacktitle=gray!75!black,
			width=\textwidth,
			left=2mm,
			right=2mm,
			top=2mm,
			bottom=2mm
			]
			\small
			You are an agent who can operate an Android phone on behalf of a user.
			Based on the user's goal or request, you may:
			\begin{itemize}[leftmargin=*,itemsep=2pt,topsep=2pt]
				\item Answer back if the request is a question or a chat message
				(e.g., ``What is my schedule for today?'').
				\item Complete tasks described in the request by performing actions
				step by step on the phone.
			\end{itemize}
			
			When given a user request, you will attempt to complete it step by step.
			At each step, you are provided with the current screenshot (including the
			original screenshot and the annotated version with bounding boxes and numeric
			indexes) and a textual history of previously executed actions.
			Based on this information and the goal, you must output exactly one action in
			the correct JSON format.
			
			\medskip
			\textbf{Termination Conditions:}
			\begin{itemize}[leftmargin=*,itemsep=0pt,topsep=0pt]
				\item If the task is completed, output:
				\texttt{\{\{action\_type:\ status, goal\_status:\ complete\}\}}
				\item If the task is infeasible, output:
				\texttt{\{\{action\_type:\ status, goal\_status:\ infeasible\}\}}
				\item If the request is a question, output:
				\texttt{\{\{action\_type:\ answer, text:\ <answer\_text>\}\}}
			\end{itemize}
			
			\medskip
			\textbf{Action Space:}
			\begin{ttfamily}\small
				\{\{action\_type:\ click, index:\ <target\_index>\}\}\\
				\{\{action\_type:\ long\_press, index:\ <target\_index>\}\}\\
				\{\{action\_type:\ input\_text, text:\ <text\_input>, index:\ <target\_index>\}\}\\
				\{\{action\_type:\ keyboard\_enter\}\}\\
				\{\{action\_type:\ navigate\_home\}\}\\
				\{\{action\_type:\ navigate\_back\}\}\\
				\{\{action\_type:\ scroll, direction:\ <up, down, left, right>, index:\ <optional\_target\_index>\}\}\\
				\{\{action\_type:\ open\_app, app\_name:\ <name>\}\}\\
				\{\{action\_type:\ wait\}\}
			\end{ttfamily}
			
		\end{tcolorbox}
		\caption{Basic prompt defining the agent role, task completion protocol, and
			available action space.}
		\label{fig:basic_prompt}
	\end{figure}
	
	\begin{figure}[h]
		\centering
		\begin{tcolorbox}[
			colback=gray!5!white,
			colframe=gray!75!black,
			title={\textbf{Action Guidance for Agentic Decision Making}},
			fonttitle=\bfseries\color{white},
			coltitle=white,
			colbacktitle=gray!75!black,
			width=\textwidth,
			left=2mm,
			right=2mm,
			top=2mm,
			bottom=2mm
			]
			\small
			This section provides detailed guidance on task completion and action execution.
			The action guidance specifies the task objective, the semantics of each available
			action, and concrete usage examples to ensure consistent and executable outputs
			from the agentic model.
			
			\medskip
			\textbf{Task Objective:} \\
			Given a user request and the current environment observation, the agent must
			select exactly one action at each step to make progress toward completing the
			task. The agent should reason about the goal, current UI state, and historical
			actions before choosing the next action.
			
			\medskip
			\textbf{General Action Constraints:}
			\begin{itemize}[leftmargin=*,itemsep=0pt,topsep=0pt]
				\item At each step, output exactly one action in valid JSON format.
				\item The selected action must be executable under the current UI state.
				\item Do not hallucinate UI elements or indexes that are not present.
				\item If the task has been completed, terminate using a \texttt{status} action.
			\end{itemize}
			
			\medskip
			\textbf{Action Definitions and Examples:}
			
			\begin{itemize}[leftmargin=*,itemsep=0pt,topsep=0pt]
				\item \texttt{click}: Tap a UI element specified by its index.
				\begin{quote}\ttfamily\small
					\{\{action\_type:\ click, index:\ 5\}\}
				\end{quote}
				\item \texttt{long\_press}: Perform a long press on a UI element.
				\begin{quote}\ttfamily\small
					\{\{action\_type:\ long\_press, index:\ 3\}\}
				\end{quote}
				\item \texttt{input\_text}: Input text into a text field.
				\begin{quote}\ttfamily\small
					\{\{action\_type:\ input\_text, text:\ meeting notes, index:\ 2\}\}
				\end{quote}
				\item \texttt{keyboard\_enter}: Press the enter key on the virtual keyboard.
				\begin{quote}\ttfamily\small
					\{\{action\_type:\ keyboard\_enter\}\}
				\end{quote}
				\item \texttt{scroll}:\ Scroll the screen in a specified direction.
				\begin{quote}\ttfamily\small
					\{\{action\_type:\ scroll, direction:\ down\}\}
				\end{quote}
				\item \texttt{navigate\_back}: Navigate to the previous screen.
				\begin{quote}\ttfamily\small
					\{\{action\_type:\ navigate\_back\}\}
				\end{quote}
				\item \texttt{navigate\_home}: Return to the home screen.
				\begin{quote}\ttfamily\small
					\{\{action\_type:\ navigate\_home\}\}
				\end{quote}
				\item \texttt{open\_app}: Open an application by name.
				\begin{quote}\ttfamily\small
					\{\{action\_type:\ open\_app, app\_name:\ Calendar\}\}
				\end{quote}
				\item \texttt{wait}: Take no action and wait for the UI to update.
				\begin{quote}\ttfamily\small
					\{\{action\_type:\ wait\}\}
				\end{quote}
				\item \texttt{status}: Indicate task completion or infeasibility.
				\begin{quote}\ttfamily\small
					\{\{action\_type:\ status, goal\_status:\ complete\}\}
				\end{quote}
				
			\end{itemize}
			
			\medskip
			\textbf{Prompt Composition:} \\
			The system prompt is provided to the model as a system-level instruction.
			The basic prompt and the action guidance are concatenated and supplied as the
			user prompt, together with task-specific observations, to guide step-by-step
			decision making.
			
		\end{tcolorbox}
		\caption{Action guidance specifying task objectives, action semantics, and usage
			examples for agentic models.}
		\label{fig:action_guidance}
	\end{figure}
	
	\clearpage
	\subsection{Example of Extracted Skill}
	In this section, we provide an example of the extracted skill. The extracted skill describes a reusable code-review behavior distilled from successful review trajectories. Rather than memorizing a task-specific solution, it abstracts the review process into a structured policy that specifies its intended usage, step-by-step execution procedure, exclusion criteria, and output format. This allows the agent to consistently perform defect-oriented reviews on new code changes while avoiding common failure modes such as speculative comments, style-only suggestions, or incomplete diff inspection.
	\begin{figure}[h]
		\centering
		\begin{tcolorbox}[
			colback=gray!5!white,
			colframe=gray!75!black,
			title={\textbf{Example of an Extracted Skill: Code Review}},
			fonttitle=\bfseries\color{white},
			coltitle=white,
			colbacktitle=gray!75!black,
			width=\textwidth,
			left=2mm,
			right=2mm,
			top=2mm,
			bottom=2mm
			]
			\small
			
			\textbf{Extracted Skill:}
			\begin{verbatim}
				<skill>
				Name: Review Agent
				
				Purpose: Perform a read-only, defect-first review of a specified code
				change and report every actionable issue that the author would likely
				fix.
				
				When to use: Review uncommitted changes, a base-branch diff, a commit,
				or a target specified by custom review instructions.
				
				Procedure:
				1. Read all applicable AGENTS.md instructions.
				2. Determine the actual change to be merged. For a base-branch review,
				resolve the upstream comparison reference when available, compute
				`git merge-base HEAD <comparison-ref>`, and inspect the diff from
				that merge base.
				3. Inspect every changed hunk together with sufficient surrounding 
				code, call sites, and relevant tests.
				4. Continue reviewing the complete diff after finding an issue.
				5. Report an issue only if it is newly introduced, demonstrable from a
				concrete execution path, materially affects correctness, security,
				performance, or maintainability, and is actionable.
				
				Do not report speculative concerns, style nits, intentional changes,
				or pre-existing issues. Do not modify files, create commits, push
				branches, post comments, or delegate the review.
				
				Output: Present findings first in severity order as
				[P0--P3] Imperative finding title --- path/to/file:line.
				For each finding, cite the smallest changed line range and explain the
				affected scenario. If no qualifying issue exists, output "No findings."
				Then summarize the overall assessment and any material test gaps or
				residual risks.
				</skill>
			\end{verbatim}
		\end{tcolorbox}
		\caption{An example of a reusable skill for code reviews.}
		\label{fig:review_skill_example}
	\end{figure}
	
	\clearpage
	\section{Additional Results}
	\subsection{Comparison Results}
\begin{figure}[b]
		\centering
		\includegraphics[width=\linewidth]{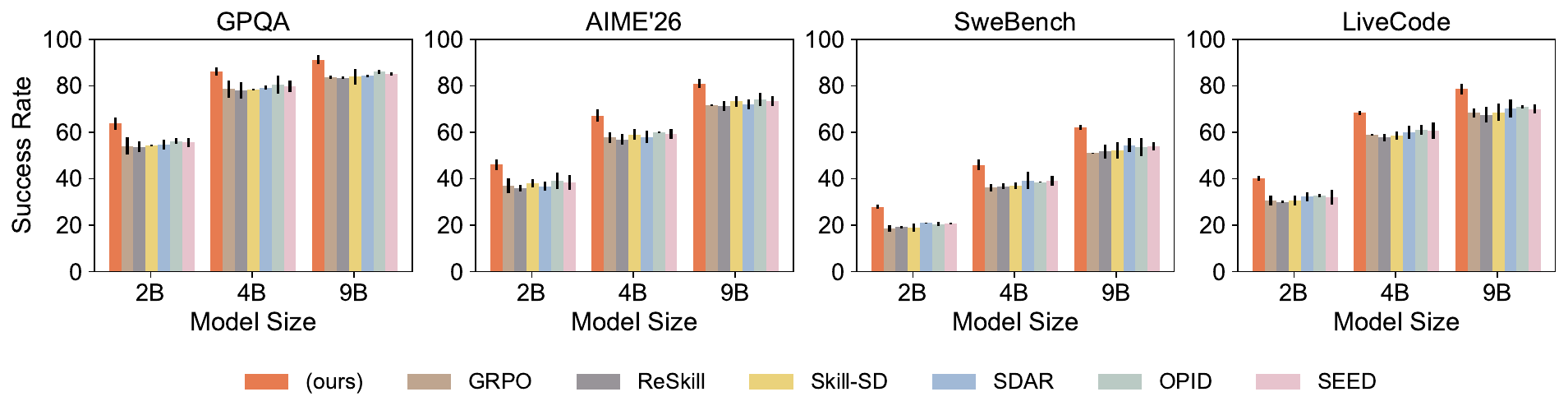}
		\caption{Performance with varying model size. \alg{} exhibits higher performance, demonstrating the effectiveness of skill-policy co-evolution compared to existing methods.}
		\label{fig:performance_1}
	\end{figure}

\begin{figure}[b]
		\centering
		\includegraphics[width=\linewidth]{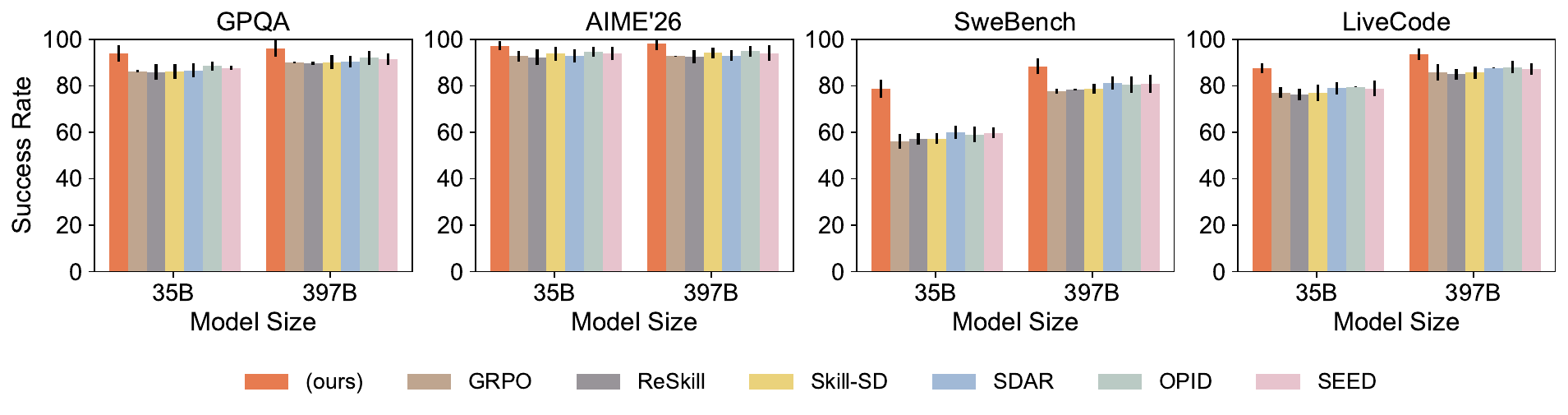}
		\caption{Performance with varying model size. \alg{} exhibits higher performance, demonstrating the effectiveness of skill-policy co-evolution compared to existing methods.}
		\label{fig:performance_2}
	\end{figure}

\begin{figure}[b]
		\centering
		\includegraphics[width=\linewidth]{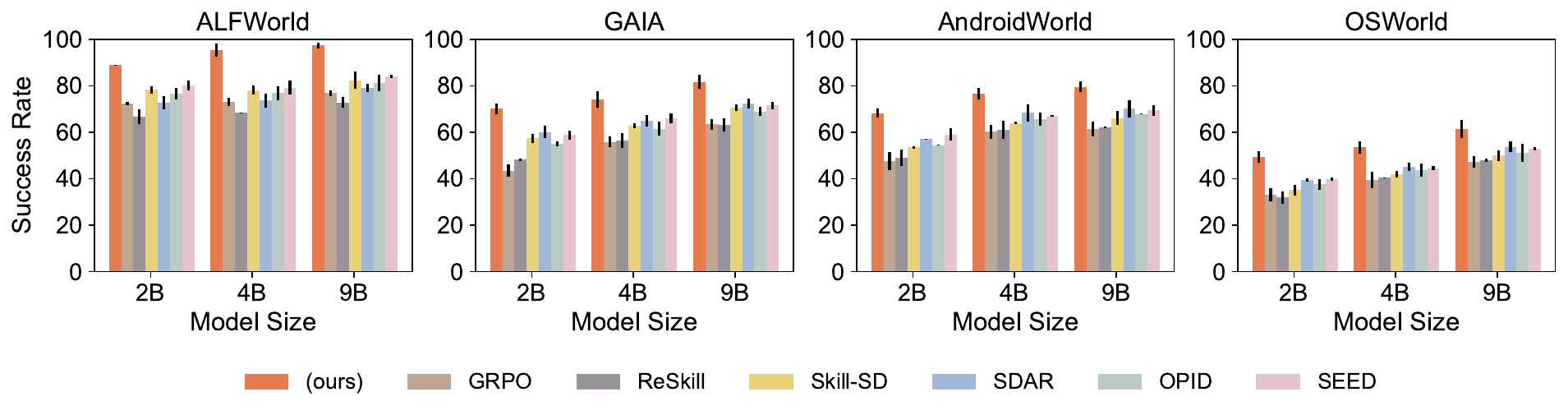}
		\caption{Performance with varying model size. \alg{} exhibits higher performance, demonstrating the effectiveness of skill-policy co-evolution compared to existing methods.}
		\label{fig:performance_3}
	\end{figure}

\begin{figure}[b]
		\centering
		\includegraphics[width=\linewidth]{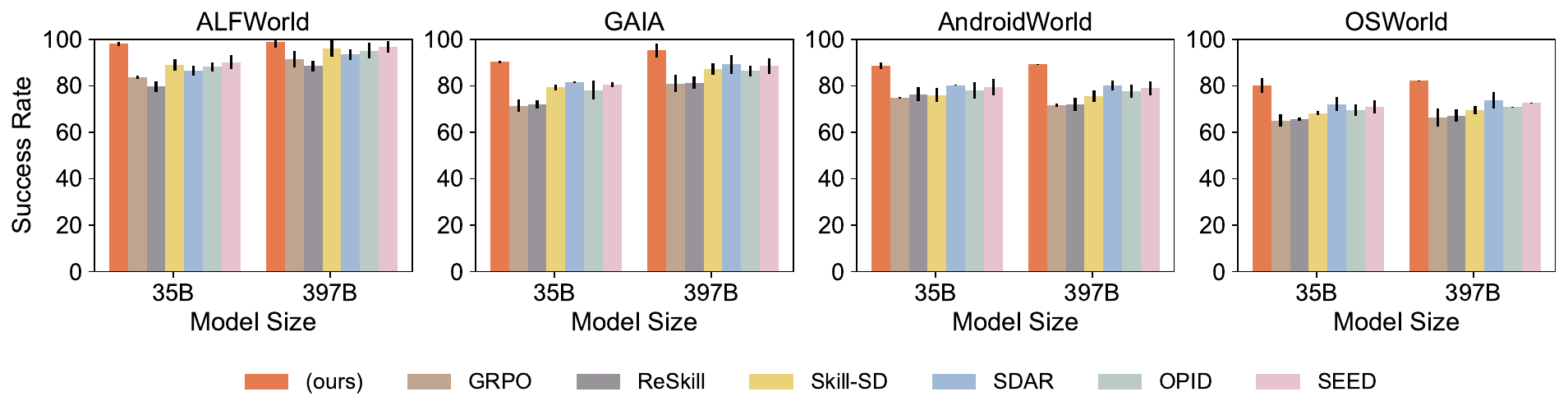}
		\caption{Performance with varying model size. \alg{} exhibits higher performance, demonstrating the effectiveness of skill-policy co-evolution compared to existing methods.}
		\label{fig:performance_4}
	\end{figure}

\begin{figure}[b]
		\centering
		\includegraphics[width=\linewidth]{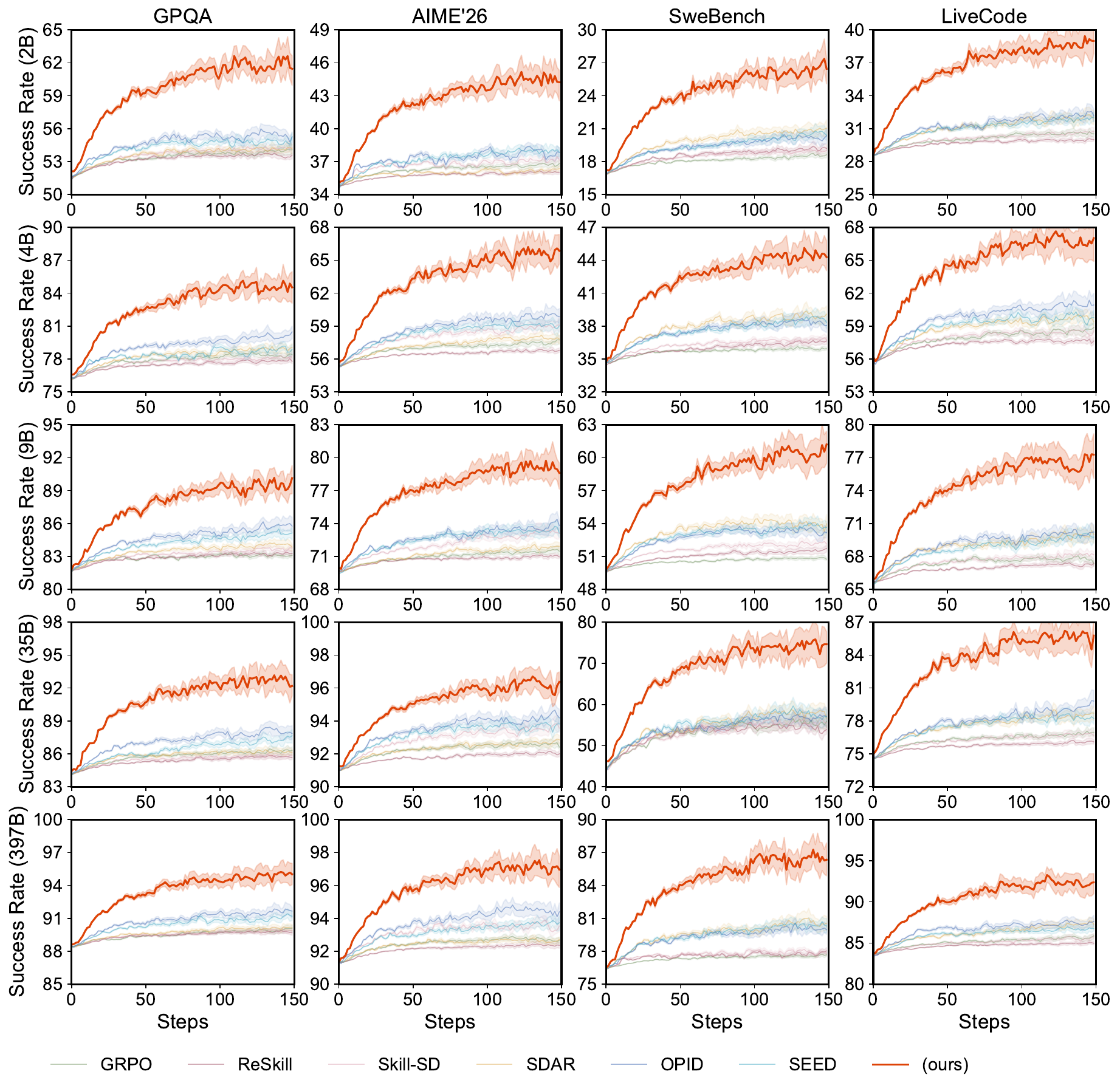}
		\caption{Training convergence with varying model size. Uncertainty intervals depict standard deviation over three seeds. \alg{} consistently and significantly surpasses existing methods in terms of evolution efficiency.}
		\label{fig:curve_1}
	\end{figure}

\begin{figure}[b]
		\centering
		\includegraphics[width=\linewidth]{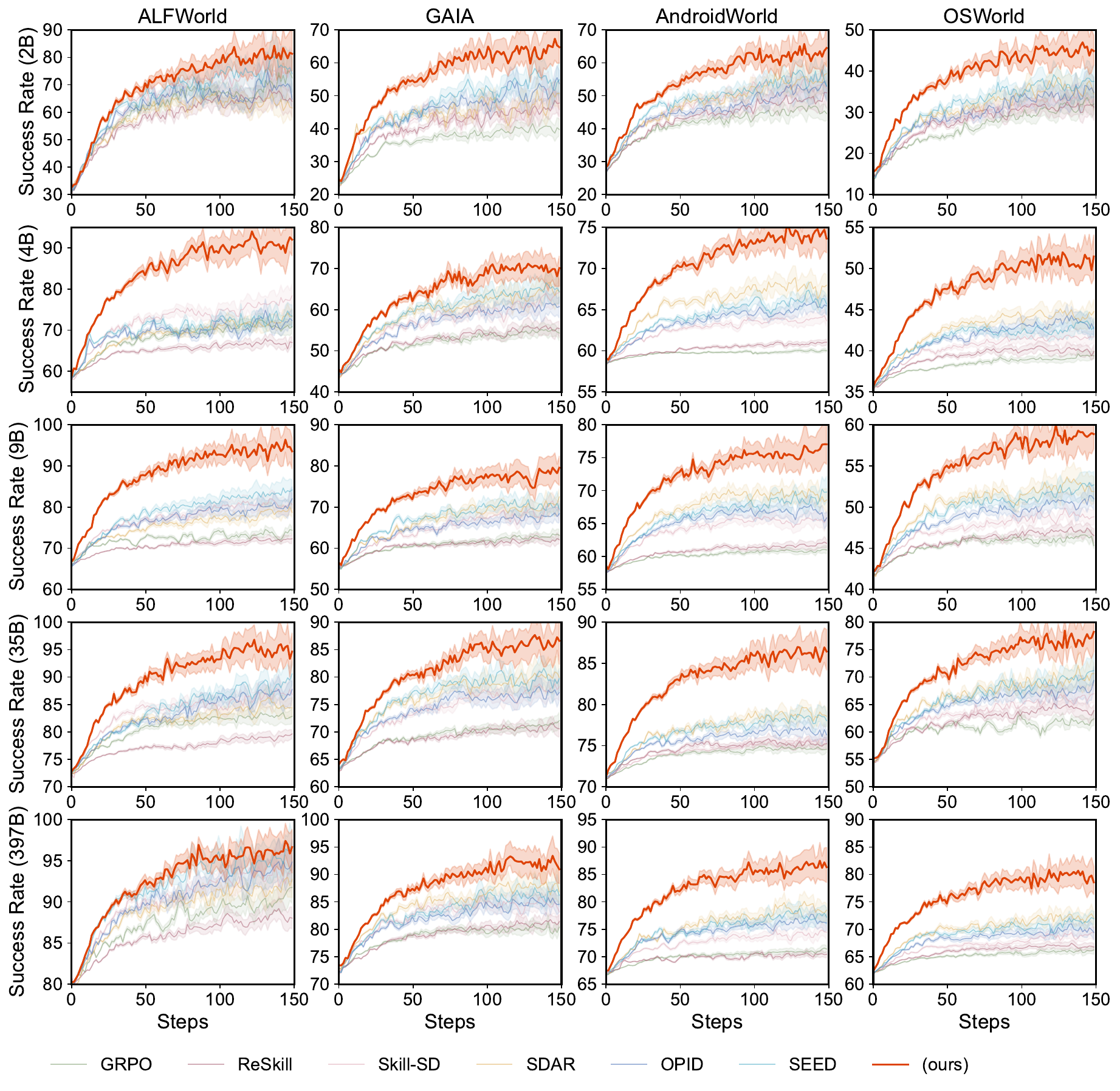}
		\caption{Training convergence with varying model size. Uncertainty intervals depict standard deviation over three seeds. \alg{} consistently and significantly surpasses existing methods in terms of evolution efficiency.}
		\label{fig:curve_2}
	\end{figure}

	We evaluate \alg{}'s performance with varying model's parameter. The comparative results are shown in \cref{tab:reasoning_full_results,tab:edgebench_results,fig:performance_1,fig:performance_2,fig:performance_3,fig:performance_4,fig:curve_1,fig:curve_2}
	
	\textbf{Summary of key findings.} The results show that \alg{} significantly improves self-evolution performance, delivering performance gains over the base model that are $30\%$-$50\%$ more than the performance gains achieved by baseline methods across diverse benchmarks and model scales, particularly on long-horizon reasoning tasks. This highlights its ability to extract informative skills that continuously support policy improvement in complex interactive environments. \alg{} also exhibits favorable scaling behavior, maintaining consistent advantages as model capacity increases while enabling smaller models to remain competitive with larger base models. Moreover, its performance continues to improve throughout training rather than plateauing prematurely, demonstrating more effective and sustained self-evolution.
	\begin{table*}[h] 
		\centering
		\caption{Performance comparison on representative reasoning and long-horizon benchmarks. The \cellcolor{blue!10}{best} and \cellcolor{blue!10}{second-best} results are highlighted. Improvement denotes the relative increase in the evolution gain achieved by \alg{} over the strongest baseline.}
		\label{tab:reasoning_full_results}
		\resizebox{\textwidth}{!}{
			\begin{tabular}{
					C{2.45cm}
					C{1.35cm}
					*{8}{C{1.25cm}}
				}
				\toprule
				\multirow{2}{*}{\textbf{Model}} &
				\multirow{2}{*}{\textbf{Method}} &
				\multicolumn{2}{c}{\textbf{Science}} &
				\multicolumn{2}{c}{\textbf{Code}} &
				\multicolumn{2}{c}{\textbf{Agent}} &
				\multicolumn{2}{c}{\textbf{GUI}}\\
				&
				& GPQA & AIME26 & SweBench & LiveCode
				& ALFWorld & GAIA & Android & OSWorld \\
				\midrule
				\multirow{9}{*}{Qwen3.5-2B}
				& Base        & 51.6 & 34.8 & 16.9 & 28.6 & 31.8 & 22.7 & 27.9 & 14.5 \\
				& GRPO        & 54.1 & 37.0 & 18.7 & 30.8 & 72.4 & 43.5 & 47.6 & 33.1 \\
				& ReSkill        & 53.8 & 36.1 & 19.3 & 30.0 & 66.7 & 48.2 & 49.1 & 32.0 \\
				& Skill-SD    & 54.3 & 38.0 & 19.0 & 30.7 & 78.2 & 57.4 & 53.6 & 35.2 \\
				& SDAR        & 54.7 & 36.8 & \cellcolor{blue!10}{21.1} & 32.3 & 72.6 & \cellcolor{blue!10}{60.1} & 57.2 & 39.5 \\
				& OPID        & \cellcolor{blue!10}{56.2} & \cellcolor{blue!10}{39.1} & 20.5 & \cellcolor{blue!10}{32.8} & 76.5 & 55.0 & 54.4 & 37.6 \\
				& SEED       & 55.6 & 38.5 & 20.8 & 32.1 & \cellcolor{blue!10}{80.3} & 58.8 & \cellcolor{blue!10}{59.1} & \cellcolor{blue!10}{40.0} \\
				& \alg{}      & \cellcolor{purple!20}{\textbf{63.7}\rlap{\textcolor{green!60!black}{\scriptsize$^{+7.5}$}}} & \cellcolor{purple!20}{\textbf{46.1}\rlap{\textcolor{green!60!black}{\scriptsize$^{+7.0}$}}} & \cellcolor{purple!20}{\textbf{28.0}\rlap{\textcolor{green!60!black}{\scriptsize$^{+6.9}$}}} & \cellcolor{purple!20}{\textbf{40.2}\rlap{\textcolor{green!60!black}{\scriptsize$^{+7.4}$}}} & \cellcolor{purple!20}{\textbf{89.0}\rlap{\textcolor{green!60!black}{\scriptsize$^{+8.7}$}}} & \cellcolor{purple!20}{\textbf{70.1}\rlap{\textcolor{green!60!black}{\scriptsize$^{+10.0}$}}} & \cellcolor{purple!20}{\textbf{68.2}\rlap{\textcolor{green!60!black}{\scriptsize$^{+9.1}$}}} & \cellcolor{purple!20}{\textbf{49.3}\rlap{\textcolor{green!60!black}{\scriptsize$^{+9.3}$}}} \\
				& Improve & 163.0\% & 162.8\% & 164.3\% & 176.2\% & 17.9\% & 26.7\% & 29.2\% & 36.5\% \\
				\midrule
				\multirow{9}{*}{Qwen3.5-4B}
				& Base        & 76.2 & 55.4 & 34.6 & 55.8 & 58.3 & 43.7 & 58.6 & 35.6 \\
				& GRPO        & 78.6 & 57.7 & 36.2 & 58.9 & 73.1 & 55.8 & 60.2 & 39.6 \\
				& ReSkill        & 78.1 & 56.9 & 36.8 & 57.8 & 68.3 & 56.4 & 61.1 & 40.4 \\
				& Skill-SD    & 78.4 & 59.1 & 37.0 & 58.7 & 78.1 & 62.8 & 64.0 & 42.0 \\
				& SDAR        & 79.2 & 58.0 & \cellcolor{blue!10}{39.2} & 60.0 & 73.6 & 64.9 & \cellcolor{blue!10}{68.3} & \cellcolor{blue!10}{45.1} \\
				& OPID        & \cellcolor{blue!10}{80.5} & \cellcolor{blue!10}{60.0} & 38.5 & \cellcolor{blue!10}{61.1} & 76.8 & 61.5 & 65.7 & 43.8 \\
				& SEED       & 79.8 & 59.4 & 39.0 & 60.7 & \cellcolor{blue!10}{79.2} & \cellcolor{blue!10}{66.0} & 67.1 & 44.6 \\
				& \alg{}      & \cellcolor{purple!20}{\textbf{86.1}\rlap{\textcolor{green!60!black}{\scriptsize$^{+5.6}$}}} & \cellcolor{purple!20}{\textbf{67.2}\rlap{\textcolor{green!60!black}{\scriptsize$^{+7.2}$}}} & \cellcolor{purple!20}{\textbf{46.0}\rlap{\textcolor{green!60!black}{\scriptsize$^{+6.8}$}}} & \cellcolor{purple!20}{\textbf{68.3}\rlap{\textcolor{green!60!black}{\scriptsize$^{+7.2}$}}} & \cellcolor{purple!20}{\textbf{95.3}\rlap{\textcolor{green!60!black}{\scriptsize$^{+16.1}$}}} & \cellcolor{purple!20}{\textbf{74.1}\rlap{\textcolor{green!60!black}{\scriptsize$^{+8.1}$}}} & \cellcolor{purple!20}{\textbf{76.5}\rlap{\textcolor{green!60!black}{\scriptsize$^{+8.2}$}}} & \cellcolor{purple!20}{\textbf{53.5}\rlap{\textcolor{green!60!black}{\scriptsize$^{+8.4}$}}} \\
				& Improve & 130.2\% & 156.5\% & 147.8\% & 135.8\% & 77.0\% & 36.3\% & 84.5\% & 88.4\% \\
				\midrule
				\multirow{9}{*}{Qwen3.5-9B}
				& Base        & 81.7 & 69.6 & 49.7 & 65.6 & 66.2 & 55.1 & 57.8 & 41.8 \\
				& GRPO        & 83.8 & 71.6 & 51.0 & 68.3 & 76.8 & 63.4 & 61.5 & 47.2 \\
				& ReSkill        & 83.4 & 71.2 & 51.7 & 67.5 & 72.8 & 63.1 & 62.0 & 47.9 \\
				& Skill-SD    & 83.9 & 73.3 & 52.3 & 68.6 & 82.4 & 70.6 & 66.1 & 50.0 \\
				& SDAR        & 84.2 & 72.0 & \cellcolor{blue!10}{54.5} & 70.4 & 79.0 & \cellcolor{blue!10}{72.3} &\cellcolor{blue!10} {70.1} & \cellcolor{blue!10}{53.8} \\
				& OPID        & \cellcolor{blue!10}{86.0} & \cellcolor{blue!10}{74.1} & 53.7 & \cellcolor{blue!10}{70.8} & 81.1 & 69.0 & 67.8 & 51.2 \\
				& SEED       & 85.2 & 73.5 & 54.0 & 70.0 & \cellcolor{blue!10}{84.0} & 71.5 & 69.4 & 52.9 \\
				& \alg{}      & \cellcolor{purple!20}{\textbf{91.2}\rlap{\textcolor{green!60!black}{\scriptsize$^{+5.2}$}}} & \cellcolor{purple!20}{\textbf{81.0}\rlap{\textcolor{green!60!black}{\scriptsize$^{+6.9}$}}} & \cellcolor{purple!20}{\textbf{62.1}\rlap{\textcolor{green!60!black}{\scriptsize$^{+7.6}$}}} & \cellcolor{purple!20}{\textbf{78.6}\rlap{\textcolor{green!60!black}{\scriptsize$^{+7.8}$}}} & \cellcolor{purple!20}{\textbf{97.4}\rlap{\textcolor{green!60!black}{\scriptsize$^{+13.4}$}}} & \cellcolor{purple!20}{\textbf{81.7}\rlap{\textcolor{green!60!black}{\scriptsize$^{+9.4}$}}} & \cellcolor{purple!20}{\textbf{79.5}\rlap{\textcolor{green!60!black}{\scriptsize$^{+9.4}$}}} & \cellcolor{purple!20}{\textbf{61.4}\rlap{\textcolor{green!60!black}{\scriptsize$^{+7.6}$}}} \\
				& Improve & 120.9\% & 153.3\% & 158.3\% & 150.0\% & 75.3\% & 54.7\% & 76.4\% & 63.3\% \\
				\midrule
				\multirow{9}{*}{Qwen3.5-35B}
				& Base        & 84.2 & 91.0 & 54.6 & 74.6 & 72.4 & 63.2 & 71.1 & 54.5 \\
				& GRPO        & 86.3 & 92.7 & 56.1 & 77.1 & 83.6 & 71.4 & 74.9 & 65.0 \\
				& ReSkill        & 85.9 & 92.2 & 57.0 & 76.2 & 79.7 & 72.0 & 76.3 & 65.7 \\
				& Skill-SD    & 86.1 & 93.8 & 57.2 & 77.0 & 89.0 & 79.4 & 76.0 & 68.2 \\
				& SDAR        & 86.6 & 92.8 & \cellcolor{blue!10}60.0 & 79.0 & 86.5 & \cellcolor{blue!10}{81.6} & \cellcolor{blue!10}80.2 & \cellcolor{blue!10}{72.1} \\
				& OPID        & \cellcolor{blue!10}{88.5} & \cellcolor{blue!10}{94.5} & 59.1 & \cellcolor{blue!10}{79.6} & \cellcolor{blue!10}{88.1} & 78.1 & 78.0 & 69.4 \\
				& SEED       & 87.7 & 93.9 & 59.7 & 78.8 & 90.2 & 80.5 & 79.4 & 71.0 \\
				& \alg{}      & \cellcolor{purple!20}{\textbf{94.0}\rlap{\textcolor{green!60!black}{\scriptsize$^{+5.5}$}}} & \cellcolor{purple!20}{\textbf{97.2}\rlap{\textcolor{green!60!black}{\scriptsize$^{+2.7}$}}} & \cellcolor{purple!20}{\textbf{78.6}\rlap{\textcolor{green!60!black}{\scriptsize$^{+18.6}$}}} & \cellcolor{purple!20}{\textbf{87.4}\rlap{\textcolor{green!60!black}{\scriptsize$^{+7.8}$}}} & \cellcolor{purple!20}{\textbf{98.1}\rlap{\textcolor{green!60!black}{\scriptsize$^{+7.9}$}}} & \cellcolor{purple!20}{\textbf{90.3}\rlap{\textcolor{green!60!black}{\scriptsize$^{+8.7}$}}} & \cellcolor{purple!20}{\textbf{88.6}\rlap{\textcolor{green!60!black}{\scriptsize$^{+8.4}$}}} & \cellcolor{purple!20}{\textbf{80.2}\rlap{\textcolor{green!60!black}{\scriptsize$^{+8.1}$}}} \\
				& Improve & 127.9\% & 77.1\% & 344.4\% & 156.0\% & 44.4\% & 47.3\% & 92.3\% & 46.0\% \\
				\midrule
				\multirow{9}{*}{Qwen3.5-397B}
				& Base        & 88.4 & 91.3 & 76.4 & 83.6 & 79.8 & 72.5 & 66.8 & 62.2 \\
				& GRPO        & 90.0 & 92.8 & 77.7 & 85.8 & 91.4 & 80.9 & 71.5 & 66.3 \\
				& ReSkill        & 89.8 & 92.4 & 78.4 & 85.0 & 88.5 & 81.3 & 71.9 & 67.2 \\
				& Skill-SD    & 90.1 & 94.1 & 78.7 & 85.7 & 96.0 & 87.3 & 75.4 & 69.5 \\
				& SDAR        & 90.4 & 93.0 & \cellcolor{blue!10}{81.2} & 87.6 & 93.4 & \cellcolor{blue!10}{89.2} & \cellcolor{blue!10}{80.1} & \cellcolor{blue!10}{73.8} \\
				& OPID        & \cellcolor{blue!10}{92.0} & \cellcolor{blue!10}{94.8} & 80.5 & \cellcolor{blue!10}{88.0} & 95.1 & 86.4 & 77.6 & 71.0 \\
				& SEED       & 91.3 & 94.0 & 81.0 & 87.2 & \cellcolor{blue!10}{96.7} & 88.5 & 79.0 & 72.6 \\
				& \alg{}      & \cellcolor{purple!20}{\textbf{96.1}\rlap{\textcolor{green!60!black}{\scriptsize$^{+4.1}$}}} & \cellcolor{purple!20}{\textbf{98.0}\rlap{\textcolor{green!60!black}{\scriptsize$^{+3.2}$}}} & \cellcolor{purple!20}{\textbf{88.4}\rlap{\textcolor{green!60!black}{\scriptsize$^{+7.2}$}}} & \cellcolor{purple!20}{\textbf{93.6}\rlap{\textcolor{green!60!black}{\scriptsize$^{+5.6}$}}} & \cellcolor{purple!20}{\textbf{99.0}\rlap{\textcolor{green!60!black}{\scriptsize$^{+2.3}$}}} & \cellcolor{purple!20}{\textbf{95.2}\rlap{\textcolor{green!60!black}{\scriptsize$^{+6.0}$}}} & \cellcolor{purple!20}{\textbf{89.3}\rlap{\textcolor{green!60!black}{\scriptsize$^{+9.2}$}}} & \cellcolor{purple!20}{\textbf{82.1}\rlap{\textcolor{green!60!black}{\scriptsize$^{+8.3}$}}} \\
				& Improve & 113.9\% & 91.4\% & 150.0\% & 127.3\% & 13.6\% & 35.9\% & 69.2\% & 71.6\% \\
				\bottomrule
			\end{tabular}
		}
	\end{table*}
	
	\begin{figure}[b]
		\centering
		\includegraphics[width=\linewidth]{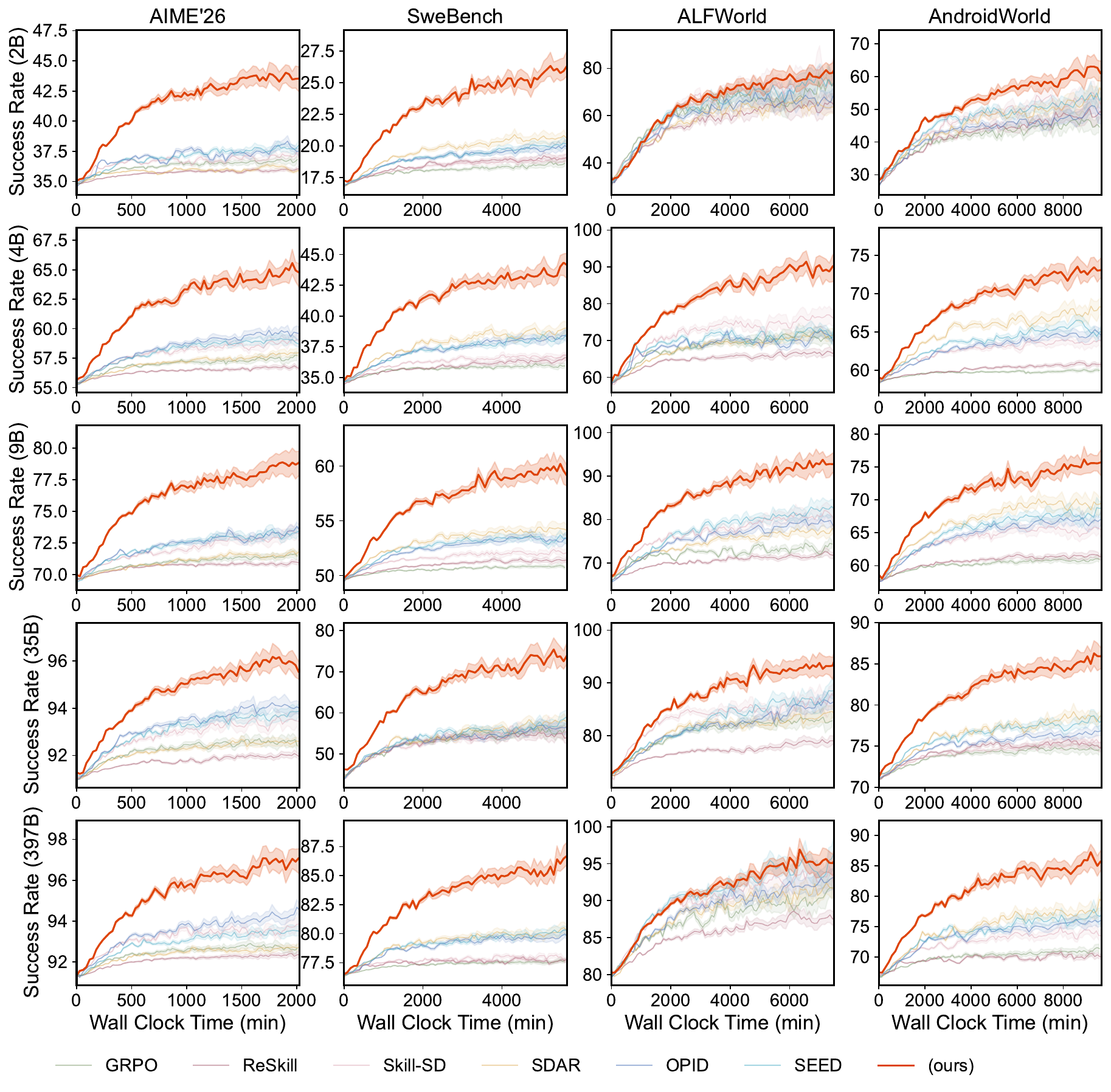}
		\caption{Training convergence with varying model size. Uncertainty intervals depict standard deviation over three seeds. \alg{} consistently and significantly surpasses existing methods in terms of runtime efficiency.}
		\label{fig:curve_time}
	\end{figure}
	
	\begin{table*}[t]
		\centering
		\caption{Comparison on EdgeBench across six real-world environment-learning domains.}
		\label{tab:edgebench_results}
		\resizebox{\textwidth}{!}{
			\begin{tabular}{
					C{2.25cm}
					C{1.35cm}
					*{6}{C{1.55cm}}
				}
				\toprule
				\multirow{2}{*}{} &
				\multirow{2}{*}{Method} &
				\multicolumn{6}{c}{EdgeBench Domains} \\
				\cmidrule(lr){3-8}
				&
				& Scientific & Systems & Optimization & Knowledge & Math & Games \\
				\midrule
				\multirow{5}{*}{Pretrained}
				& Opus 4.8    & 23.3 & 53.4 & 28.9 & 27.8 & 22.7 & 31.1 \\
				& GPT-5.5     & 26.4 & 47.5 & 27.5 & 31.0 & 22.7 & 24.8 \\
				& GPT-5.4     & 22.7 & 40.0 & 25.8 & 27.1 & 5.1 & 21.0 \\
				& GLM-5.1     & 19.9 & 32.6 & 21.2 & 21.3 & 5.9 & 20.1 \\
				& DS-V4       & 20.6 & 28.0 & 16.5 & 24.8 & 4.4 & 9.6 \\
				\midrule
				\multirow{8}{*}{Baseline (397B)}
				& Base        & 8.4  & 16.8 & 5.7  & 12.1 & 7.6  & 6.9  \\
				& GRPO        & 11.6 & 20.3 & 5.8 & 14.7 & 9.4 & 7.2 \\
				& ReSkill        & 13.9 & 18.8 & 7.1 & 13.9 & 8.0 & 6.8 \\
				& Skill-SD    & 15.7 & 19.6 & 13.4 & 17.3 & 9.8 & 15.1 \\
				& SDAR        & 17.8 & 32.2 & 18.7 & 21.5 & 14.9 & 18.8 \\
				& OPID        & 19.4 & 34.1 & 17.5 & 23.2 & 13.7 & 20.5 \\
				& SEED        & 18.7 & 33.5 & 18.1 & 22.7 & 14.2 & 19.9 \\
				& \alg{}      & 19.6 & 40.5 & 20.8 & 26.4 & 15.6 & 23.1 \\
				\bottomrule
			\end{tabular}
		}
	\end{table*}
	
	\clearpage
	\subsection{Environment Learning Capability}
	We provide a detailed evaluation of environment learning capability on EdgeBench. After training, each agent continuously interacts with the environment during inference, and its performance is recorded under different interaction time. Longer runtimes allow the agent to accumulate more trajectories and feedback, enabling us to measure whether it can learn from its interaction history and progressively improve subsequent behavior.
	
\begin{figure}[h]
		\centering
		\includegraphics[width=0.9\linewidth]{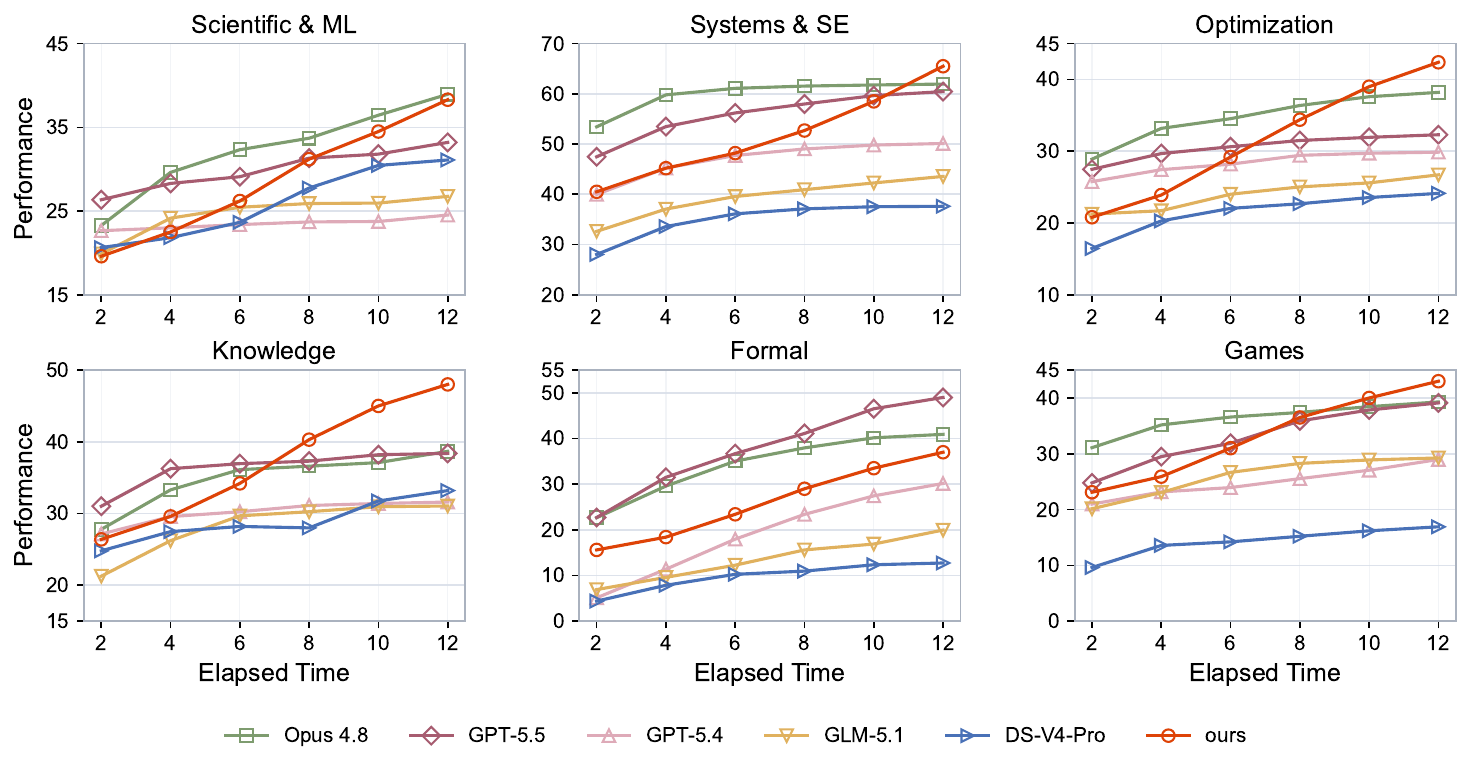}
		\caption{Performance of \alg{} across increasing interaction time on EdgeBench.}
		\label{fig:infer_curve}
	\end{figure}

	As shown in \cref{tab:interction_time,tab:domain_interaction_time,fig:infer_curve}, \alg{} starts with a moderate performance at 2h, comparable to GPT-5.4, but improves substantially as the interaction time increases. The improvement does not merely result from executing more actions; it indicates that the agent can summarize accumulated experience, extract reusable skills, and apply them to later decisions. In comparison, baseline models improve more slowly or plateau earlier, suggesting that they make less effective use of additional interaction experience.
	These results demonstrate that the skill extraction capability learned during training remains effective at inference time. Consequently, \alg{} can continuously acquire knowledge from the environment and refine its behavior through interaction, exhibiting stronger environment learning capability across different interaction time.
	
	\begin{table}[h]
		\centering
		\caption{Model performance across different interaction time.}
		\vspace{0.5em}
		\label{tab:interction_time}
		\resizebox{0.6\linewidth}{!}{
			\begin{tabular}{lcccccc}
				\toprule
				Model & @2h & @4h & @6h & @8h & @10h & @12h \\
				\midrule
				Claude Opus 4.8 & 33.2 & 38.5 & 40.8 & 42.1 & 43.3 & 44.2 \\
				GPT-5.5 & 31.2 & 36.0 & 38.2 & 40.3 & 42.1 & 43.1 \\
				GPT-5.4 & 25.0 & 28.2 & 30.3 & 32.1 & 33.3 & 34.2 \\
				GLM-5.1 & 21.4 & 24.2 & 26.8 & 28.2 & 29.1 & 30.4 \\
				DS-V4-Pro & 17.1 & 21.1 & 22.9 & 23.8 & 25.1 & 25.7 \\
				\alg{}  & 25.3 & 28.7 & 33.2 & 38.4 & 43.0 & 47.2 \\
				\bottomrule
			\end{tabular}
		}
		\vspace{-1em}
	\end{table}
	
	\begin{table}[h]
		\centering
		\caption{Performance of \alg{} across increasing interaction time on EdgeBench.}
		\vspace{0.5em}
		\label{tab:domain_interaction_time}
		\resizebox{0.6\linewidth}{!}{
			\begin{tabular}{lcccccc}
				\toprule
				Domain & @2h & @4h & @6h & @8h & @10h & @12h \\
				\midrule
				Scientific   & 19.6 & 22.5 & 26.2 & 31.2 & 34.5 & 38.3 \\
				Systems      & 40.5 & 45.2 & 48.2 & 52.7 & 58.5 & 65.5 \\
				Optimization & 20.8 & 23.9 & 29.2 & 34.4 & 39.0 & 42.4 \\
				Knowledge    & 26.4 & 29.6 & 34.2 & 40.3 & 45.0 & 48.0 \\
				Formal       & 15.6 & 18.4 & 23.4 & 29.0 & 33.5 & 37.0 \\
				Games        & 23.1 & 25.9 & 31.0 & 36.5 & 40.0 & 43.0 \\
				\bottomrule
			\end{tabular}
		}
	\end{table}
	
	\clearpage
	\subsection{Visualization of Velocity Field}
	We visualize the learned velocity field in the trajectory-representation space to examine whether it faithfully captures the behavioral effect of an extracted skill. Starting from the same initial trajectory distribution, we repeatedly apply a fixed skill to obtain the ground-truth sequence of policies and their corresponding rollout distributions. In addition, we recursively evolve the initial distribution using the learned skill-induced velocity field. We utilize PCA~\citep{abdi2010principal} to project the high-dimensional trajectory representations into a two-dimensional space for visualization. 
	
\begin{figure}[h]
		\centering
		\includegraphics[width=\linewidth]{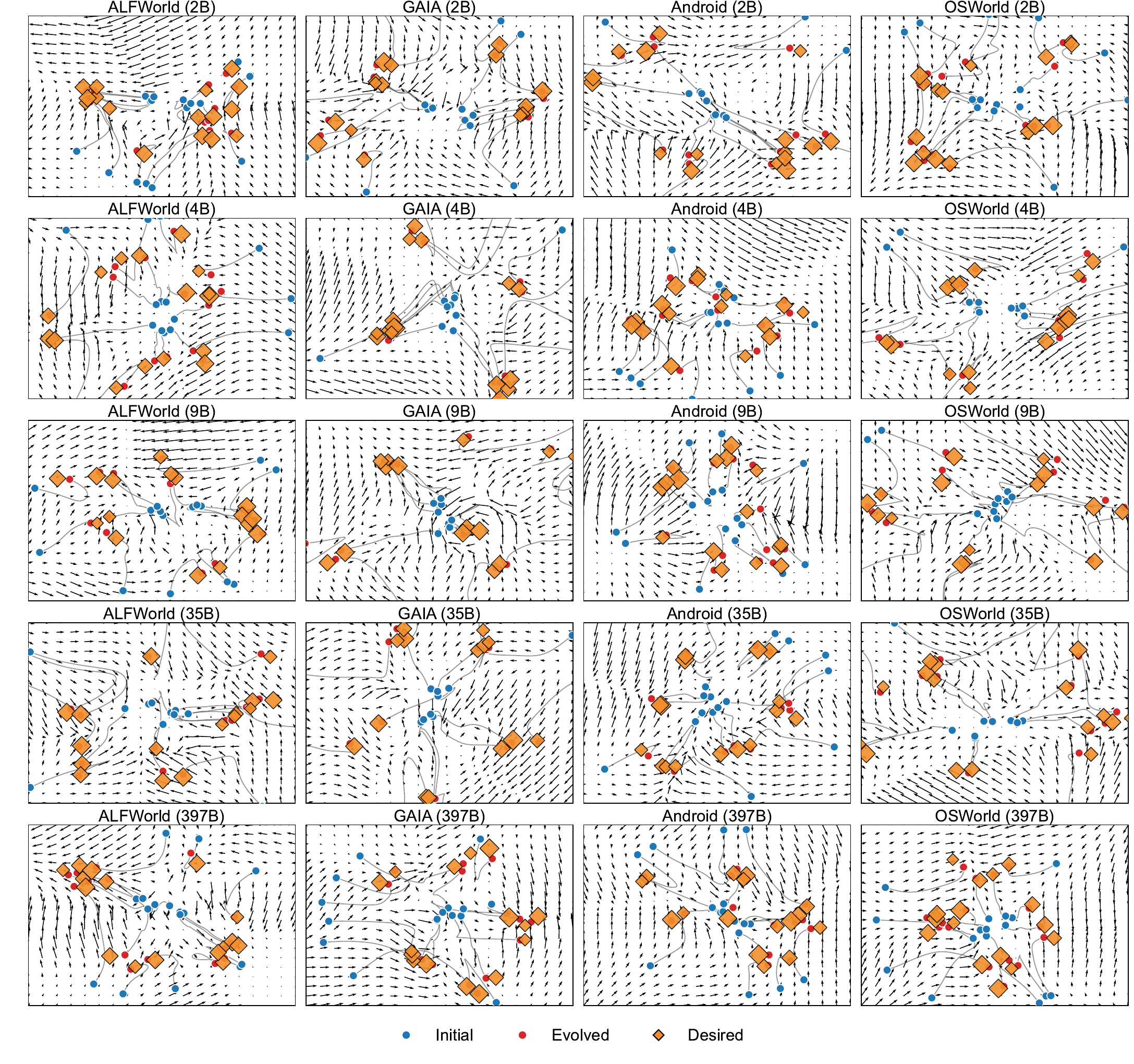}
		\caption{Long-term evolution fidelity of the learned skill-induced velocity field. We compare trajectory distributions obtained by repeatedly internalizing the same skill into the policy with distributions predicted through multi-step velocity-field rollout. The close agreement demonstrates that the learned field faithfully captures the accumulated long-term effect of skills on policy evolution.}
		\label{fig:velocity}
	\end{figure}

	As illustrated in \cref{fig:velocity}, we first observe that the learned velocity field contains attracting fixed points in the trajectory-representation space. Around these regions, the integrated velocity becomes negligible, so recursively evolved representations are gradually drawn into the corresponding basins of attraction. This indicates that the velocity field does not induce unbounded distributional drift, but instead drives trajectory representations toward stable, absorbing-like states.
	
	Second, the predicted final distribution closely follows the direction and magnitude of the ground-truth distributional shift. This demonstrates that the velocity field captures the cumulative behavioral effect of repeatedly applying a skill and provides an effective representation of long-term policy evolution without repeatedly collecting full rollouts.
	
	\clearpage
	\subsection{Distribution of Successful and Failed Trajectories}
\begin{figure}[h]
		\centering
		\includegraphics[width=\linewidth]{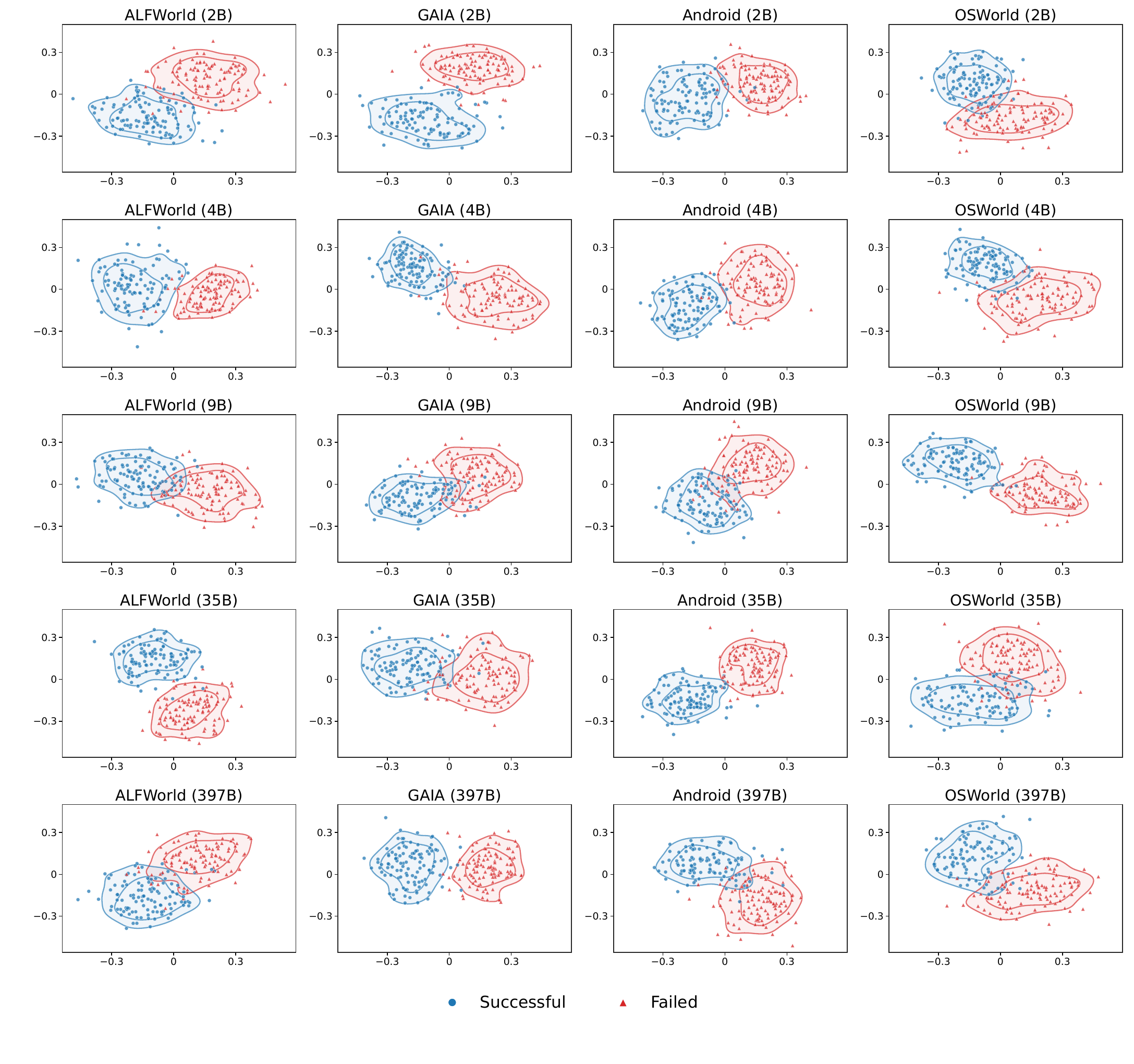}
		\vspace{-2em}
		\caption{Schematic visualization of successful and failed trajectories in the trajectory representation space. Successful trajectories form relatively compact clusters, with small distances among trajectories within each cluster. Failed trajectories generally occupy distinct regions farther from the successful clusters, although some overlap remains.}
		\label{fig:distribution}
	\end{figure}

	As illustrated in \cref{fig:distribution}, we visualize successful and failed trajectories encoded by the fixed T5 encoder. Successful trajectories form a relatively compact cluster, whereas failed trajectories are more dispersed and generally lie farther from the region occupied by successful ones. Although this visualization does not establish that embedding distance is a direct measure of correctness or that reducing this distance necessarily improves task performance, this pattern suggests that the representation space captures distinctions associated with task outcomes, providing qualitative evidence of task-relevant semantic structure. It therefore supports using proximity to the successful-trajectory distribution as a surrogate signal for evaluating skill-induced behavioral changes.
	
	\clearpage
	\subsection{Correlation Analysis between Skill Extraction and Policy Improvement}
\begin{figure}[h]
		\centering
		\includegraphics[width=\linewidth]{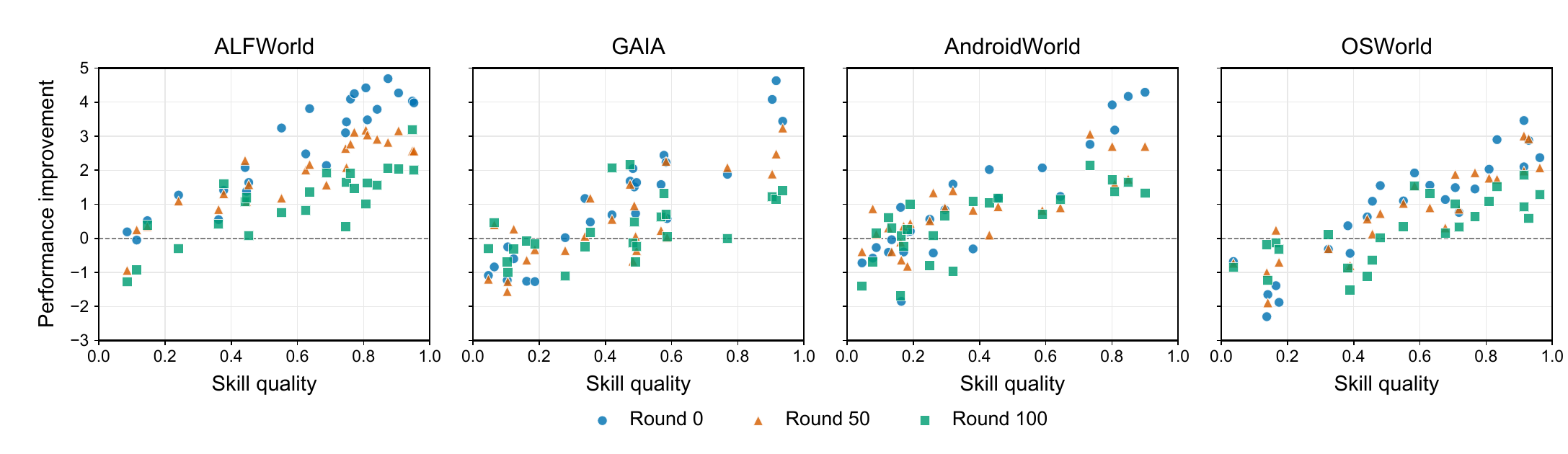}
		\caption{Correlation Analysis between skill extraction and policy improvement. We verify the policy trained on $0$, $50$, and $100$ steps. Performance gain is positively correlated with skill quality across all stages.}
		\label{fig:correlation}
	\end{figure}

	We conduct a correlation analysis to investigate the relationship between skill extraction capability and subsequent policy improvement during joint training. Specifically, at different training stages, we record the skill extraction scores and measure the corresponding policy performance gains over the subsequent fixed training intervals. As illustrated in \cref{fig:correlation}, performance gain is positively correlated with skill quality. This positive relationship remains strong as policy training progresses, showing no apparent weakening at later stages. High-quality skills therefore continue to provide substantial performance gains, even for policies that have already undergone extensive training.
	
	\clearpage
	\subsection{Impact of Reweighting Parameter $\beta$}
	\label{sec:beta}
\begin{figure}[h]
		\centering
		\includegraphics[width=\linewidth]{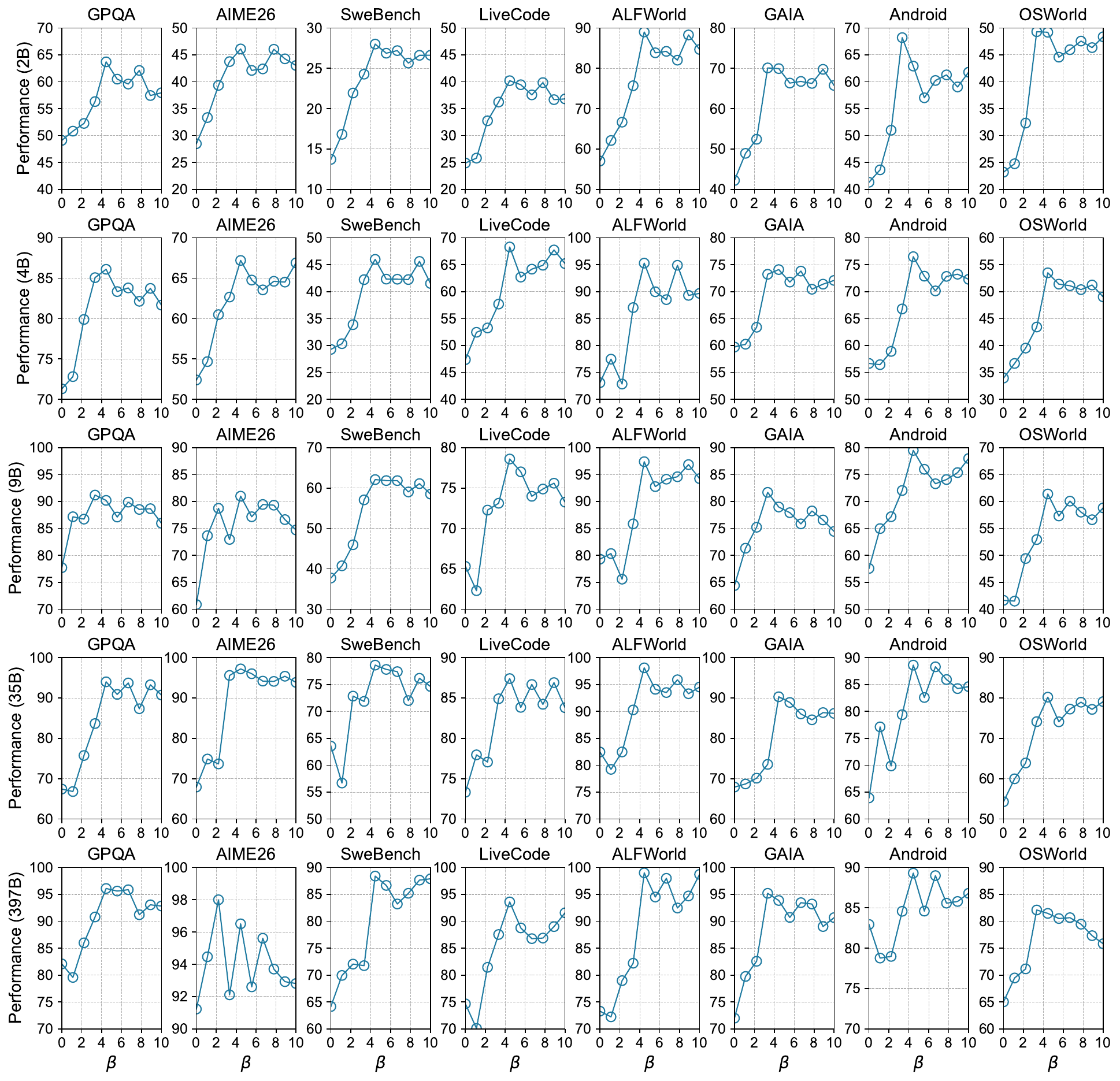}
		\caption{Performance with varying reweighting parameter $\beta$.}
		\label{fig:beta}
	\end{figure}

	We investigate the impact of the reweighting parameter $\beta$, which controls the extent to which high-reward trajectories are emphasized when constructing the target distribution. As shown in \cref{fig:beta}, performance is maximized at a moderate value of $\beta$. A small $\beta$ produces insufficient separation between high- and low-quality trajectories, resulting in a weak evolution signal. In contrast, an excessively large $\beta$ over-concentrates the target distribution on a small set of trajectories, reducing diversity and leading to less stable optimization. These results validate the use of a moderate reweighting strength to balance exploitation of promising behaviors and coverage of diverse trajectories.
	
	\clearpage
	\subsection{Ablation Studies}
	In this section, we assess the effect of key components by ablating them under the same setting.
	
\begin{figure}[h]
		\centering
		\includegraphics[width=\linewidth]{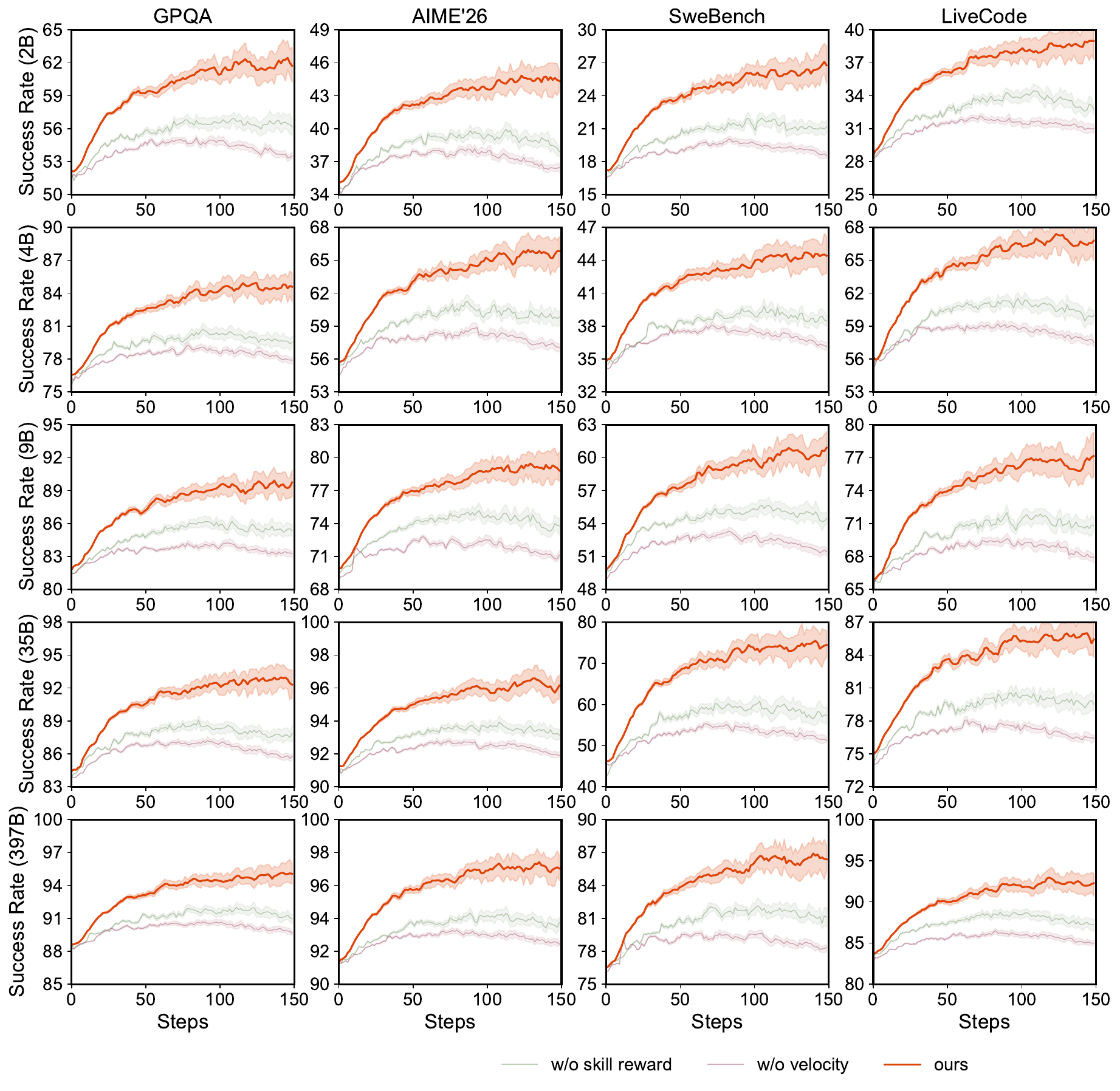}
		\caption{Performance comparison between \alg{} and ablating key components, including skill reward and skill training.}
		\label{fig:ablation_1}
	\end{figure}

\begin{figure}[h]
		\centering
		\includegraphics[width=\linewidth]{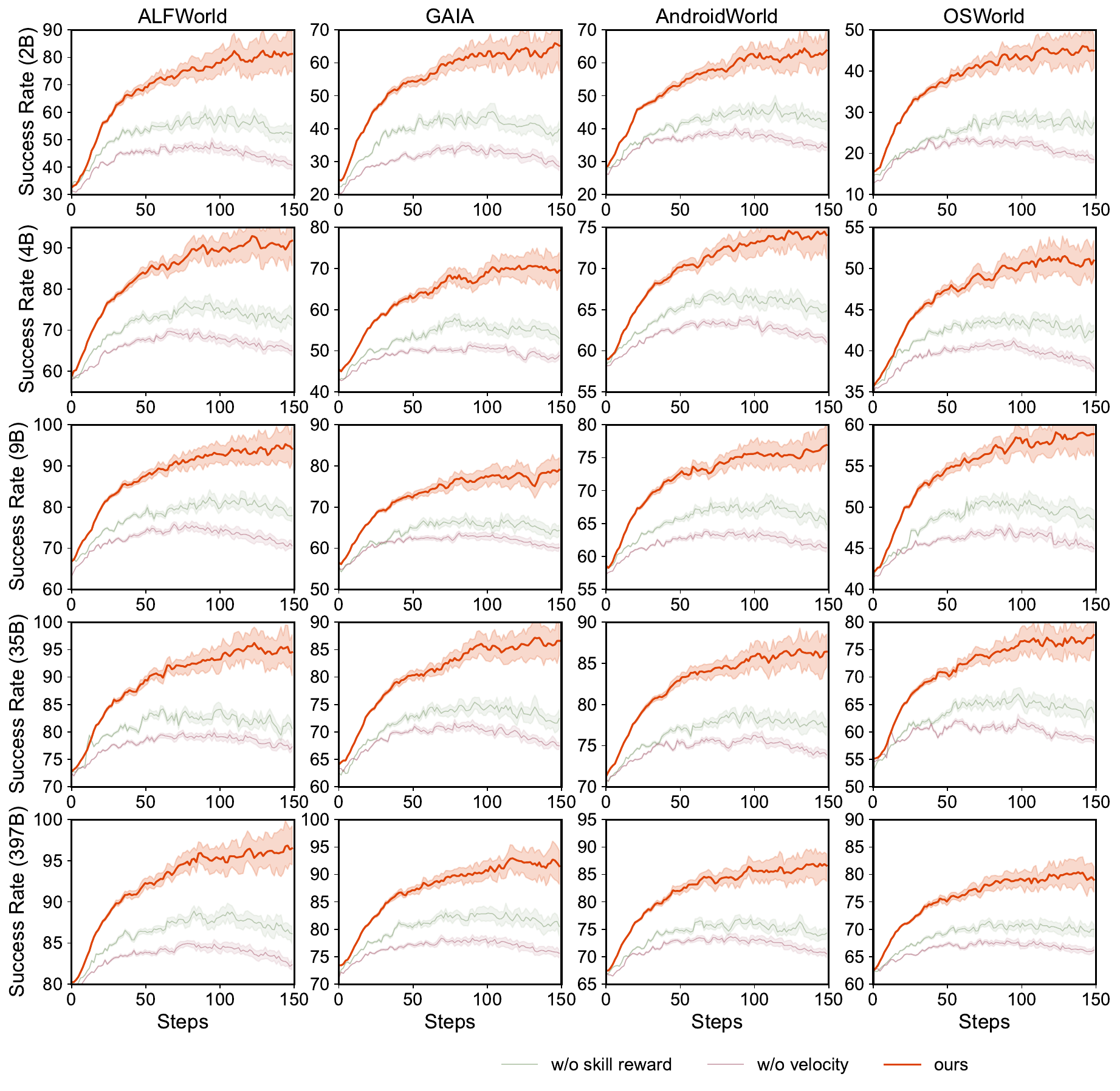}
		\caption{Performance comparison between \alg{} and ablating key components, including skill reward and skill training.}
		\label{fig:ablation_2}
	\end{figure}

	Without skill extraction training, the agent’s skill extraction capability gradually deteriorates as its policy improves. Although the policy initially benefits from internalizing previously extracted skills, these skills progressively become redundant, while the agent fails to continuously extract new skills that match its evolving improvement demands. Consequently, the quality of the extracted skills decreases, providing increasingly weak supervision for policy optimization and causing performance improvement to plateau or regress. \cref{fig:ablation_1,fig:ablation_2} underscore the importance of jointly training skill extraction and policy optimization for sustained self-evolution.
	
	Without the evolution-aware skill reward, the agent evaluates skills using their immediate skill-conditioned performance gains. As analyzed previously in \cref{sec:challenge}, this intuitive objective induces gradient misalignment between skill extraction and policy optimization: skill extraction favors skills that produce large immediate policy changes, whereas policy internalization aims to reduce the policy’s dependence on these skills. This conflict prevents the two objectives from improving jointly and leads to unstable long-term evolution. \cref{fig:ablation_1,fig:ablation_2} highlight the necessity of evaluating skills from the perspective of long-term trajectory evolution to maintain skill-policy alignment.
	
	\clearpage
	\subsection{Impact of Trajectory Evolution Step}
	\label{sec:evolution_step}
	We investigate the impact of trajectory evolution steps by replacing our convergence-based evolution with a fixed number of steps. As shown in \cref{tab:evolve_step}, the result remains stable across different step choices, indicating that the learned velocity field generalize well in a larger region of the trajectory space to simulate evolution.
	
	In addition, increasing the fixed step number generally improves performance, since additional evolution better captures the long-term behavioral effect of a skill. However, the gains gradually diminish, and all fixed-step variants remain inferior to \alg{} across benchmarks and model scales. This indicates that different trajectories and skills evolve at different rates, making a single fixed step number unsuitable for all cases.
	
	Importantly, \alg{} does not determine the final evolved trajectory representation using a predefined number of evolution steps. Instead, it repeatedly applies the learned velocity field until two consecutive representations satisfy the convergence criterion $|z_j^i(c)-z_j^{i-1}(c)|_2\leq\epsilon$. This adaptive strategy provides sufficient evolution for trajectories undergoing substantial changes while avoiding unnecessary updates for trajectories that have already stabilized. It therefore produces a more faithful evolved distribution and enables more reliable evaluation of the evolution-aware skill reward.
	\begin{table*}[h]  
		\centering
		\caption{Performance comparison with different numbers of fixed evolution steps. The \cellcolor{purple!20}{best} and \cellcolor{blue!10}{second-best} results are highlighted.}
		\label{tab:evolve_step}
		\resizebox{\textwidth}{!}{
			\begin{tabular}{
					C{2.45cm}
					C{1.35cm}
					*{8}{C{1.25cm}}
				}
				\toprule
				\multirow{2}{*}{\textbf{Model}} &
				\multirow{2}{*}{\textbf{Step}} &
				\multicolumn{2}{c}{\textbf{Science}} &
				\multicolumn{2}{c}{\textbf{Code}} &
				\multicolumn{2}{c}{\textbf{Agent}} &
				\multicolumn{2}{c}{\textbf{GUI}}\\
				&
				& GPQA & AIME26 & SweBench & LiveCode
				& ALFWorld & GAIA & Android & OSWorld \\
				\midrule
				
				\multirow{8}{*}{Qwen3.5-2B}
				& Base & 51.6 & 34.8 & 16.9 & 28.6 & 31.8 & 22.7 & 27.9 & 14.5 \\
				& $1$ & 57.4 & 40.2 & 21.3 & 33.2 & 53.5 & 40.7 & 41.2 & 26.0 \\
				& $2$ & 59.5 & 42.1 & 23.3 & 35.3 & 64.4 & 49.7 & 48.9 & 32.6 \\
				& $3$ & 61.0 & 44.3 & 25.1 & 37.9 & 73.8 & 57.6 & 56.1 & 38.8 \\
				& $4$ & 62.4 & \cellcolor{blue!10}{45.7} & 26.5 & \cellcolor{blue!10}{39.5} & 81.6 & 64.2 & 62.1 & 44.0 \\
				& $5$ & \cellcolor{blue!10}{63.2} & 45.4 & \cellcolor{blue!10}{27.4} & 39.2 & \cellcolor{blue!10}{86.7} & \cellcolor{blue!10}{68.5} & \cellcolor{blue!10}{66.0} & \cellcolor{blue!10}{47.4} \\
				& $6$ & 62.9 & 45.0 & 27.1 & 38.8 & 85.6 & 67.6 & 65.2 & 46.7 \\
				& \alg{} & \cellcolor{purple!20}{\textbf{63.7}}
				& \cellcolor{purple!20}{\textbf{46.1}}
				& \cellcolor{purple!20}{\textbf{28.0}}
				& \cellcolor{purple!20}{\textbf{40.2}}
				& \cellcolor{purple!20}{\textbf{89.0}}
				& \cellcolor{purple!20}{\textbf{70.1}}
				& \cellcolor{purple!20}{\textbf{68.2}}
				& \cellcolor{purple!20}{\textbf{49.3}} \\
				\midrule
				\multirow{8}{*}{Qwen3.5-4B}
				& Base & 76.2 & 55.4 & 34.6 & 55.8 & 58.3 & 43.7 & 58.6 & 35.6 \\
				& $1$ & 81.0 & 61.1 & 39.2 & 60.8 & 72.4 & 55.3 & 64.5 & 41.5 \\
				& $2$ & 82.6 & 63.1 & 41.2 & 63.0 & 79.4 & 61.0 & 67.9 & 44.9 \\
				& $3$ & 84.4 & 64.6 & 43.7 & 65.0 & 85.4 & 68.2 & 70.3 & 47.9 \\
				& $4$ & \cellcolor{blue!10}{85.6} & 65.9 & \cellcolor{blue!10}{45.3} & 66.6 & 90.4 & \cellcolor{blue!10}{72.8} & 72.5 & 50.5 \\
				& $5$ & 85.3 & \cellcolor{blue!10}{66.7} & 45.0 & \cellcolor{blue!10}{67.7} & \cellcolor{blue!10}{93.6} & 72.2 & 74.2 & \cellcolor{blue!10}{52.1} \\
				& $6$ & 84.9 & 66.4 & 44.6 & 67.4 & 92.9 & 71.5 & \cellcolor{blue!10}{75.4} & 51.7 \\
				& \alg{} & \cellcolor{purple!20}{\textbf{86.1}}
				& \cellcolor{purple!20}{\textbf{67.2}}
				& \cellcolor{purple!20}{\textbf{46.0}}
				& \cellcolor{purple!20}{\textbf{68.3}}
				& \cellcolor{purple!20}{\textbf{95.3}}
				& \cellcolor{purple!20}{\textbf{74.1}}
				& \cellcolor{purple!20}{\textbf{76.5}}
				& \cellcolor{purple!20}{\textbf{53.5}} \\
				\midrule
				\multirow{8}{*}{Qwen3.5-9B}
				& Base & 81.7 & 69.6 & 49.7 & 65.6 & 66.2 & 55.1 & 57.8 & 41.8 \\
				& $1$ & 86.3 & 75.1 & 54.7 & 70.8 & 78.1 & 65.2 & 65.0 & 48.3 \\
				& $2$ & 87.9 & 77.0 & 56.9 & 73.1 & 84.0 & 70.3 & 69.1 & 52.0 \\
				& $3$ & 89.1 & 79.1 & 58.8 & 76.0 & 87.9 & 74.6 & 74.6 & 55.5 \\
				& $4$ & 90.1 & \cellcolor{blue!10}{80.5} & 60.5 & \cellcolor{blue!10}{77.9} & 91.3 & 78.2 & \cellcolor{blue!10}{78.1} & 58.3 \\
				& $5$ & \cellcolor{blue!10}{90.7} & 80.2 & \cellcolor{blue!10}{61.5} & 77.6 & 94.2 & \cellcolor{blue!10}{80.5} & 77.7 & \cellcolor{blue!10}{60.2} \\
				& $6$ & 90.4 & 79.8 & 61.2 & 77.2 & \cellcolor{blue!10}{96.0} & 80.0 & 77.2 & 59.8 \\
				& \alg{} & \cellcolor{purple!20}{\textbf{91.2}}
				& \cellcolor{purple!20}{\textbf{81.0}}
				& \cellcolor{purple!20}{\textbf{62.1}}
				& \cellcolor{purple!20}{\textbf{78.6}}
				& \cellcolor{purple!20}{\textbf{97.4}}
				& \cellcolor{purple!20}{\textbf{81.7}}
				& \cellcolor{purple!20}{\textbf{79.5}}
				& \cellcolor{purple!20}{\textbf{61.4}} \\
				\midrule
				\multirow{8}{*}{Qwen3.5-35B}
				& Base & 84.2 & 91.0 & 54.6 & 74.6 & 72.4 & 63.2 & 71.1 & 54.5 \\
				& $1$ & 88.9 & 94.0 & 64.2 & 79.7 & 82.2 & 73.5 & 76.9 & 63.0 \\
				& $2$ & 90.6 & 95.0 & 68.5 & 82.0 & 87.0 & 78.6 & 80.2 & 67.9 \\
				& $3$ & 92.4 & \cellcolor{blue!10}{96.9} & 72.3 & 84.9 & 91.2 & 82.0 & 83.2 & 74.6 \\
				& $4$ & \cellcolor{blue!10}{93.5} & 96.6 & 75.5 & \cellcolor{blue!10}{86.7} & 94.7 & 85.1 & 85.8 & \cellcolor{blue!10}{78.9} \\
				& $5$ & 93.2 & 96.2 & \cellcolor{blue!10}{77.6} & 86.4 & \cellcolor{blue!10}{96.9} & 87.6 & \cellcolor{blue!10}{87.4} & 78.4 \\
				& $6$ & 92.8 & 95.9 & 77.1 & 86.0 & 96.4 & \cellcolor{blue!10}{89.2} & 87.0 & 77.8 \\
				& \alg{} & \cellcolor{purple!20}{\textbf{94.0}}
				& \cellcolor{purple!20}{\textbf{97.2}}
				& \cellcolor{purple!20}{\textbf{78.6}}
				& \cellcolor{purple!20}{\textbf{87.4}}
				& \cellcolor{purple!20}{\textbf{98.1}}
				& \cellcolor{purple!20}{\textbf{90.3}}
				& \cellcolor{purple!20}{\textbf{88.6}}
				& \cellcolor{purple!20}{\textbf{80.2}} \\
				\midrule
				
				\multirow{8}{*}{Qwen3.5-397B}
				& Base & 88.4 & 91.3 & 76.4 & 83.6 & 79.8 & 72.5 & 66.8 & 62.2 \\
				& $1$ & 92.1 & 94.5 & 81.2 & 87.6 & 87.1 & 81.1 & 74.2 & 68.8 \\
				& $2$ & 93.4 & 95.7 & 83.4 & 89.4 & 90.7 & 85.4 & 78.5 & 72.5 \\
				& $3$ & \cellcolor{blue!10}{95.7} & 96.9 & 86.1 & 91.0 & 95.3 & 89.1 & 81.7
				& 77.7 \\
				& $4$ & 95.4 & \cellcolor{blue!10}{97.7} & \cellcolor{blue!10}{87.8} & 92.3 & \cellcolor{blue!10}{98.2} & 92.2 & 84.5 & \cellcolor{blue!10}{81.0} \\
				& $5$ & 95.0 & 97.4 & 87.5 & \cellcolor{blue!10}{93.1} & 97.8 & \cellcolor{blue!10}{94.2} & 86.8 & 80.6 \\
				& $6$ & 94.7 & 97.0 & 87.1 & 92.8 & 97.4 & 93.7 & \cellcolor{blue!10}{88.3} & 80.1 \\
				& \alg{} & \cellcolor{purple!20}{\textbf{96.1}}
				& \cellcolor{purple!20}{\textbf{98.0}}
				& \cellcolor{purple!20}{\textbf{88.4}}
				& \cellcolor{purple!20}{\textbf{93.6}}
				& \cellcolor{purple!20}{\textbf{99.0}}
				& \cellcolor{purple!20}{\textbf{95.2}}
				& \cellcolor{purple!20}{\textbf{89.3}}
				& \cellcolor{purple!20}{\textbf{82.1}} \\
				\bottomrule
			\end{tabular}
		}
	\end{table*}
	
	\clearpage
	\subsection{Skill Extraction Capability}
	We further examine the skill extraction capability throughout self-evolution using the skill metric introduced in SkillsBench~\citep{li2026skillsbench}. This metric evaluates whether an extracted skill provides effective and transferable guidance for solving downstream tasks.
	
\begin{figure}[h]
		\centering
		\includegraphics[width=\linewidth]{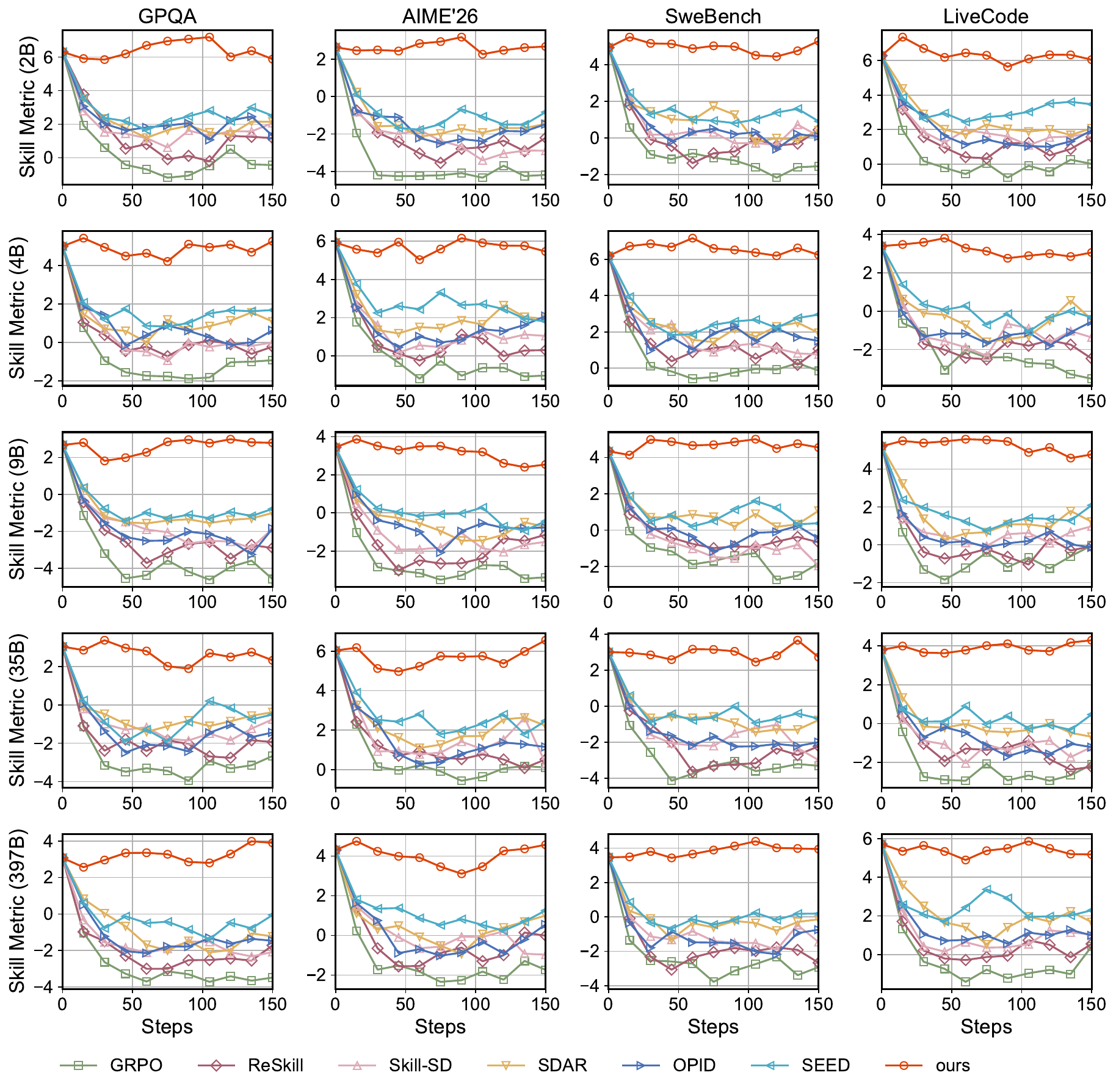}
		\caption{The value of skill metric of diverse methods during training in SkillsBench.}
		\label{fig:skill_1}
	\end{figure}

\begin{figure}[h]
		\centering
		\includegraphics[width=\linewidth]{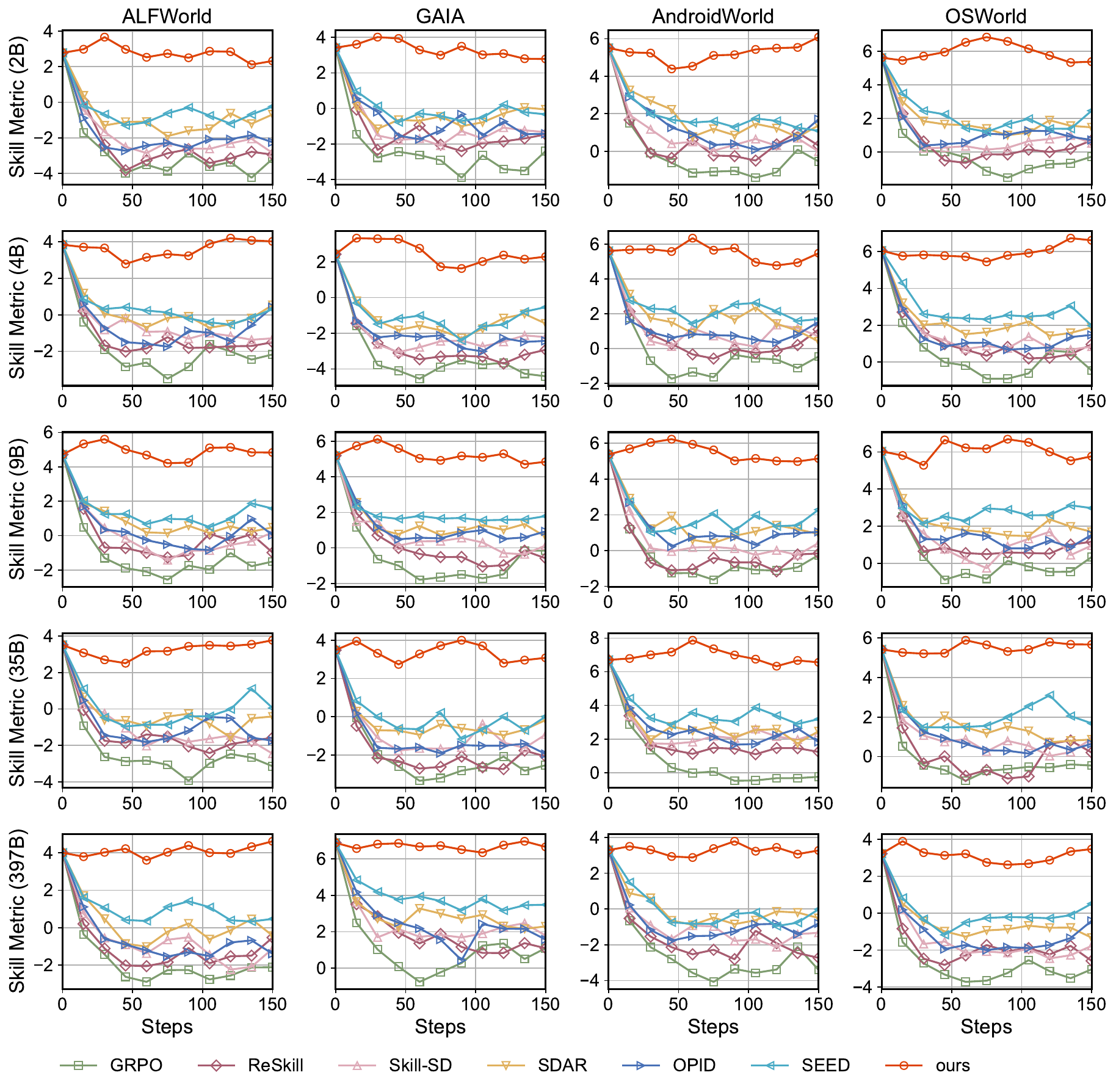}
		\caption{The value of skill metric of diverse methods during training in SkillsBench.}
		\label{fig:skill_2}
	\end{figure}

	As shown in \cref{fig:skill_1,fig:skill_2}, all methods initially achieve positive skill metrics because useful knowledge can be readily extracted from the trajectories generated by the base policy. As training proceeds, however, the skill metrics of baseline methods decrease rapidly and frequently approach zero or become negative. This degradation consistently occurs across model scales and is particularly pronounced on long-horizon agentic and GUI tasks. Although \textrm{SEED} and \textrm{SDAR} occasionally retain moderately positive values, their skill quality remains unstable and substantially lower than that of \alg{}.
	
	This degradation occurs because the reasoning patterns of the evolving policy gradually specialize towards problem-solving, while baseline methods fail to adapt their skill extraction capability accordingly. Their later skills therefore become less informative for the policy’s current needs, weakening subsequent policy improvement. In contrast, \alg{} maintains a consistently positive skill metric, demonstrating its ability to continuously extract informative skills that support sustained self-evolution.
	
	\clearpage
	\subsection{Skill-policy Gradient Similarity Distribution}
\begin{figure}[h]
		\centering
		\vspace{-1em}
		\includegraphics[width=0.85\linewidth]{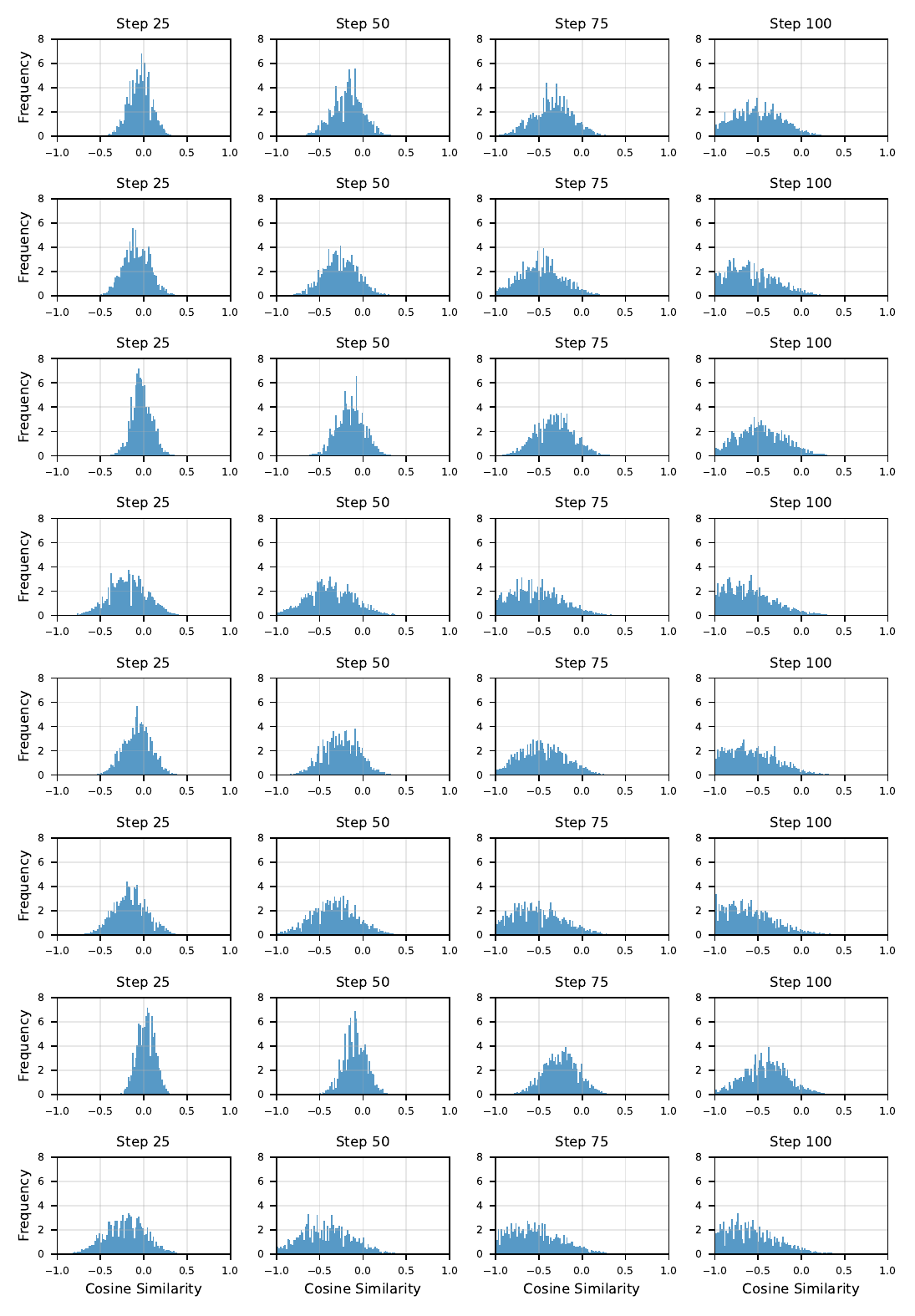}
		\vspace{-1.5em}
		\caption{Illustration of the cosine similarity distributions of the naive skill extraction objective at different training steps across diverse environments. As training progresses, the cosine similarity increasingly shifts toward $-1$, indicating that skill extraction and policy optimization become progressively more conflicting and interfere with each other's optimization.}
		\label{fig:misalign_1}
	\end{figure}

\begin{figure}[h]
		\centering
		\includegraphics[width=0.85\linewidth]{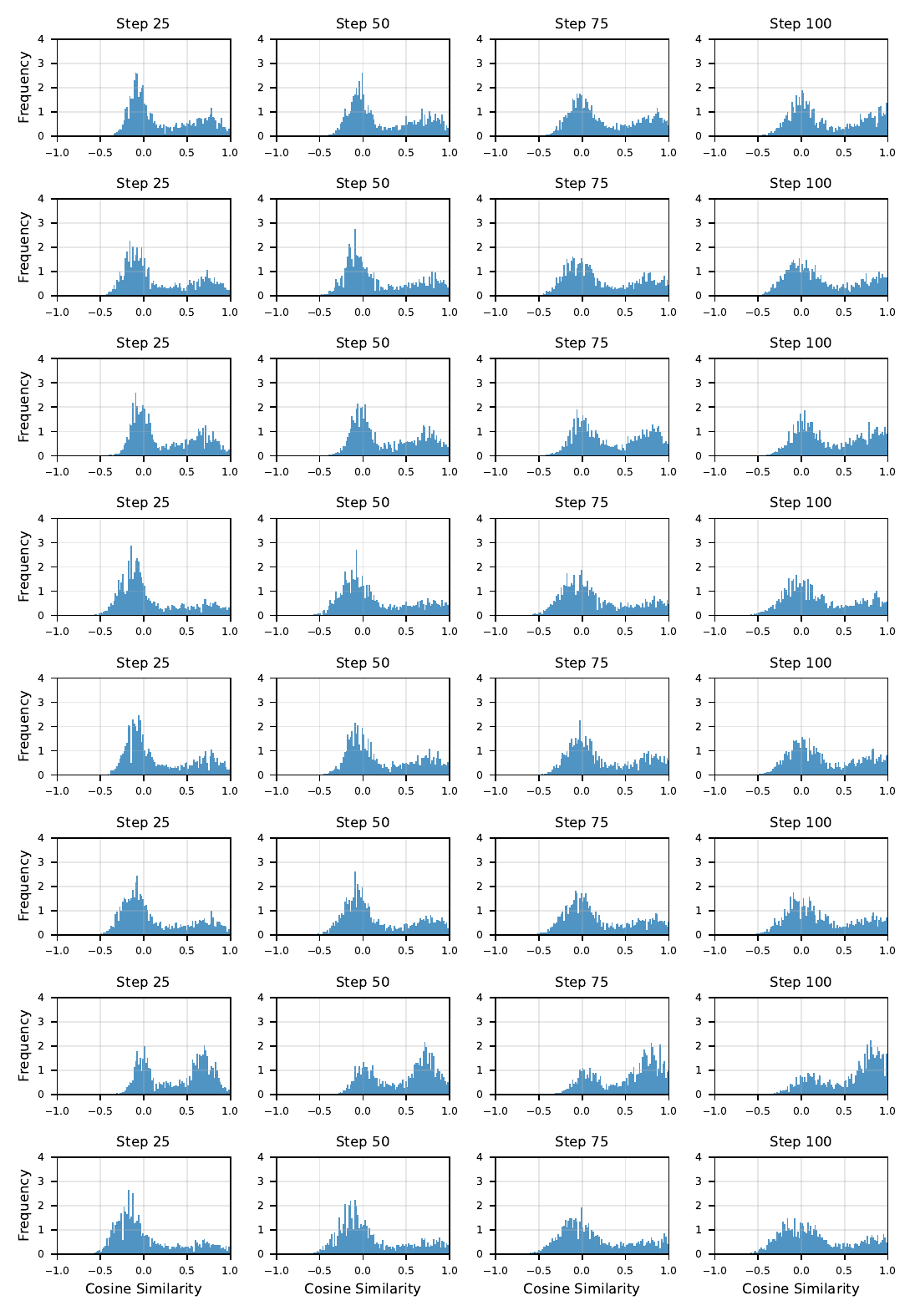}
		\vspace{-1.5em}
		\caption{Illustration of the cosine similarity distributions of \alg{} at different training steps across diverse environments. The distributions remain concentrated around $0$ and $1$, indicating that skill extraction is either largely non-interfering with or positively aligned with policy optimization.}
		\label{fig:misalign_2}
	\end{figure}

	We validate the skill-policy misalignment by tracking the cosine similarity between the gradients of skill extraction and policy optimization. To clarify, we do not treat the performance gain in \cref{eq:skill} as a detached reward for training skill extraction. In fact, skill extraction and policy optimization share the same parameters , and we differentiate the entire objective, including ($J(\pi_\theta)$).
	As shown in \cref{fig:misalign_1}, the distribution of gradient similarity between skill extraction and policy improvement progressively shift toward negative values during training, indicating that skill extraction increasingly conflicts with policy improvement, as this objective may bring undesirable optimization behavior by degrading the policy performance for higher skill measurement.
	\clearpage
	In contrast, as illustrated in \cref{fig:misalign_2}, the distribution of \alg{} gradually concentrates around $0$ and $1$. This indicates that skill extraction updates are either approximately orthogonal to policy optimization, thereby avoiding interference, or positively aligned with it, thereby jointly improving the policy. These results empirically validate the identified skill-policy misalignment and demonstrate that our evolution-aware skill training objective effectively alleviates gradient conflicts during self-evolution.
	
	\clearpage
	\subsection{Convergence}
	\subsubsection{OPD Loss}
\begin{figure}[h]
		\centering
		\includegraphics[width=\linewidth]{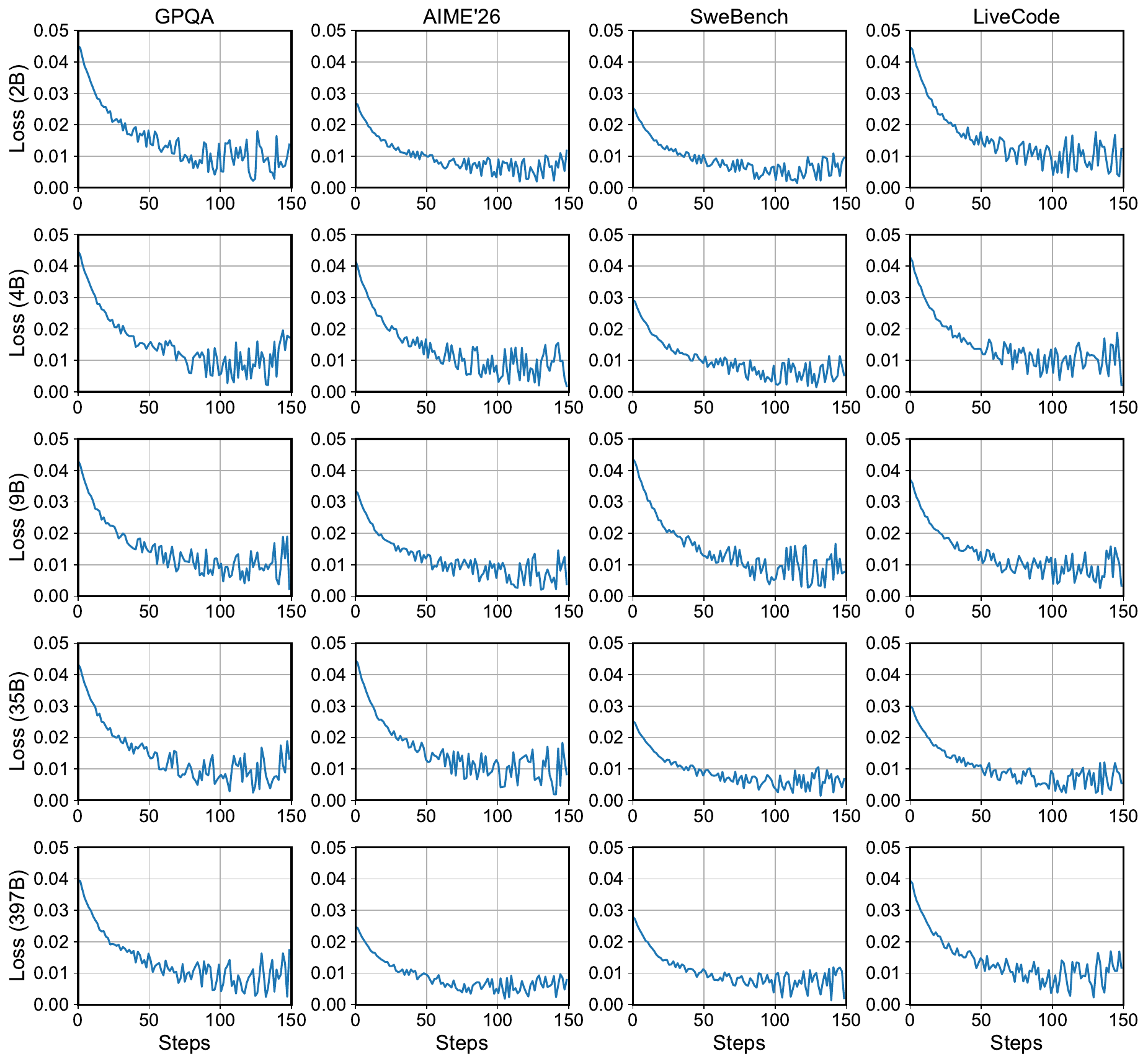}
		\caption{The value of the OPD loss. Its stable convergence demonstrates reliable optimization of the skill-induced evolution, which is crucial for ensuring consistent policy improvement throughout self-evolution.}
		\label{fig:loss_opd_1}
	\end{figure}

\begin{figure}[h]
		\centering
		\includegraphics[width=\linewidth]{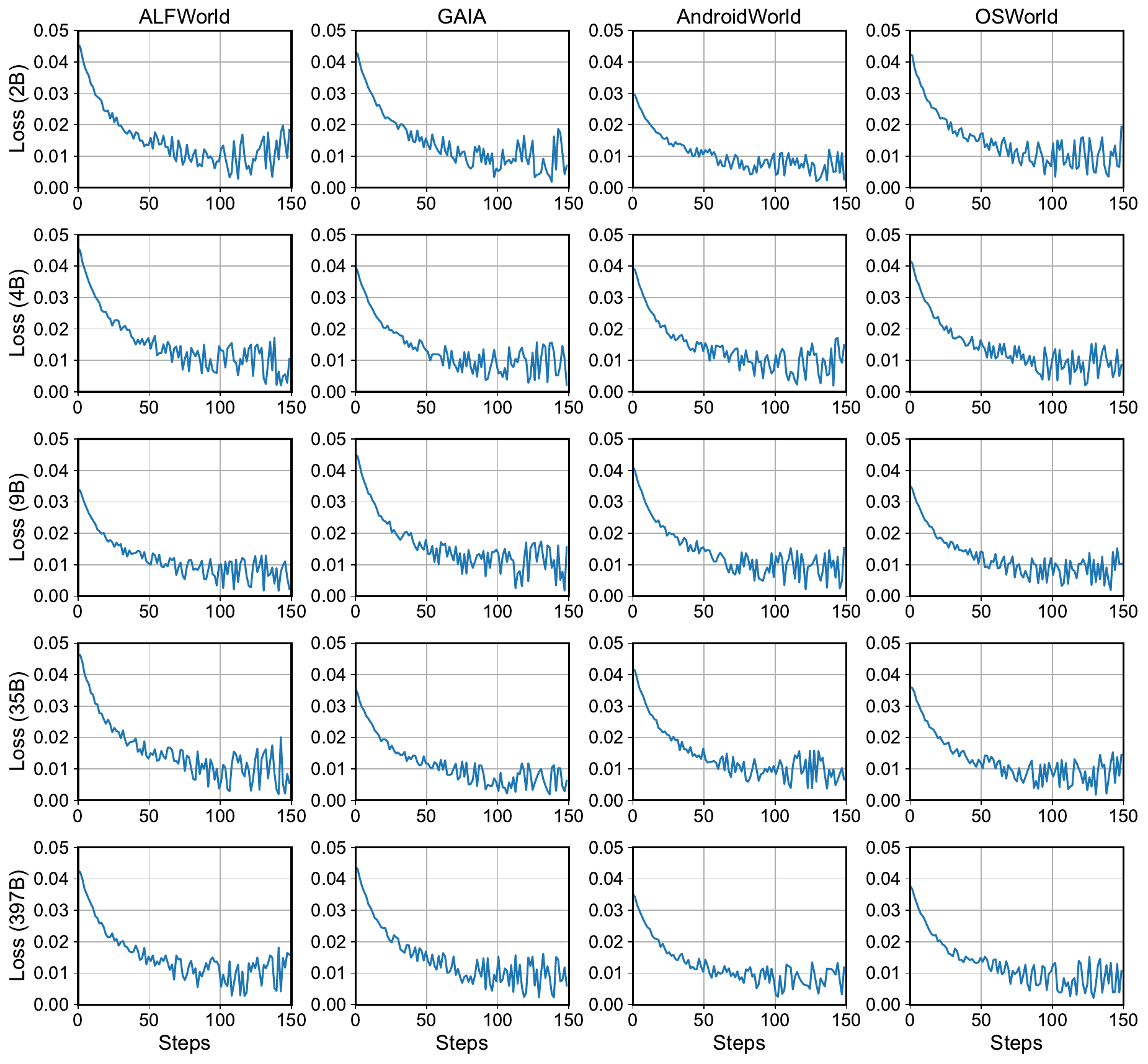}
		\caption{The value of the OPD loss.}
		\label{fig:loss_opd_2}
	\end{figure}

	As shown in \cref{fig:loss_opd_1,fig:loss_opd_2}, the OPD loss decreases rapidly during the early training stage and subsequently stabilizes at a low value across benchmarks and model scales. This indicates that the policy can effectively internalize the behavioral guidance provided by the extracted skills. The mild fluctuations at later stages are expected because both the on-policy trajectories and skill-conditioned targets continuously change as the policy evolves.
	\clearpage
	\subsubsection{Skill Loss}
\begin{figure}[h]
		\centering
		\includegraphics[width=\linewidth]{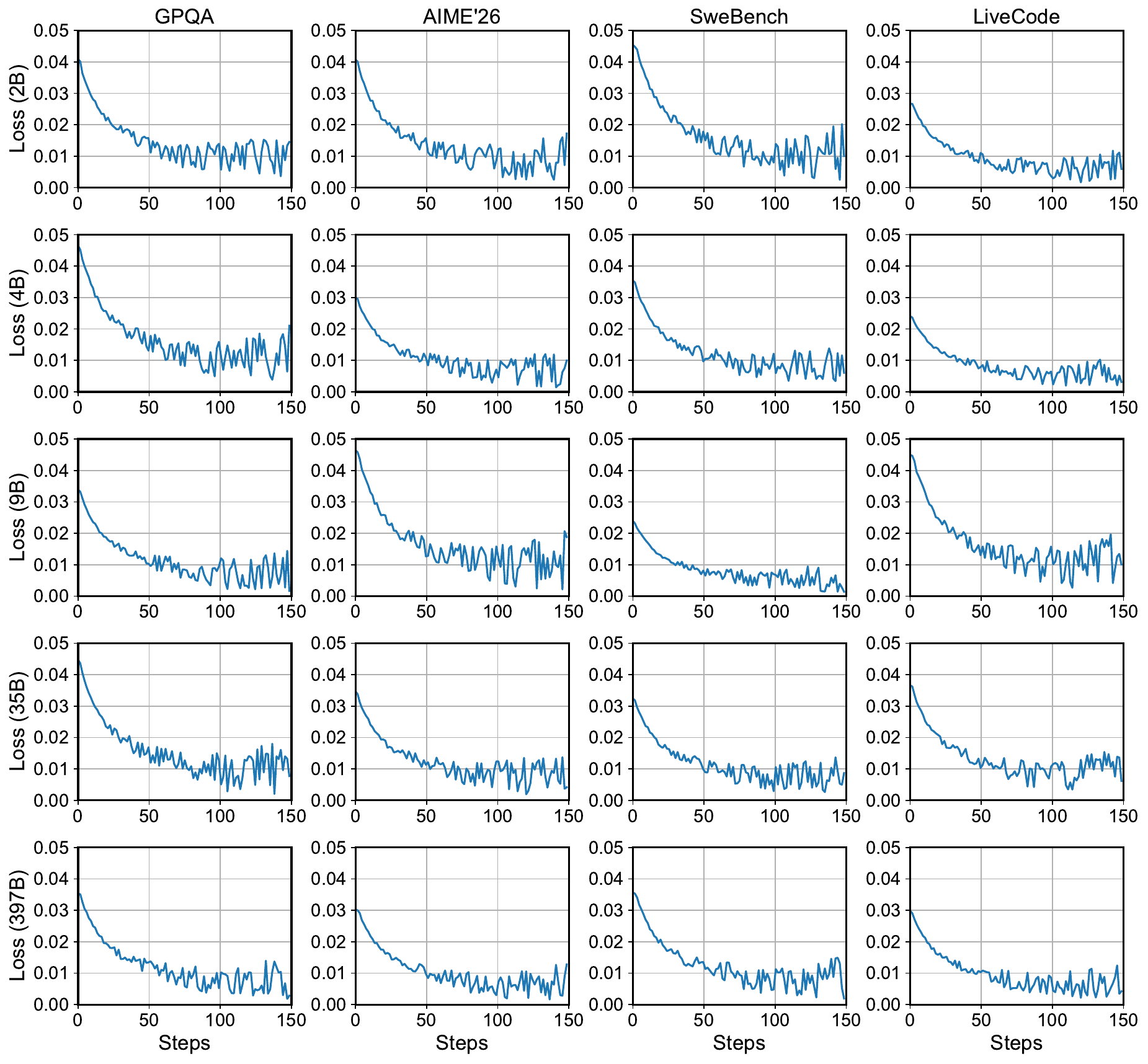}
		\caption{The value of the skill extraction loss. Its stable convergence suggests that the velocity field learned by \alg{} generalizes well to simulate policy evolution, enabling the proposed evolution-aware reward to provide a reliable learning signal for stable skill extraction training.}
		\label{fig:loss_skill_1}
	\end{figure}

\begin{figure}[h]
		\centering
		\includegraphics[width=\linewidth]{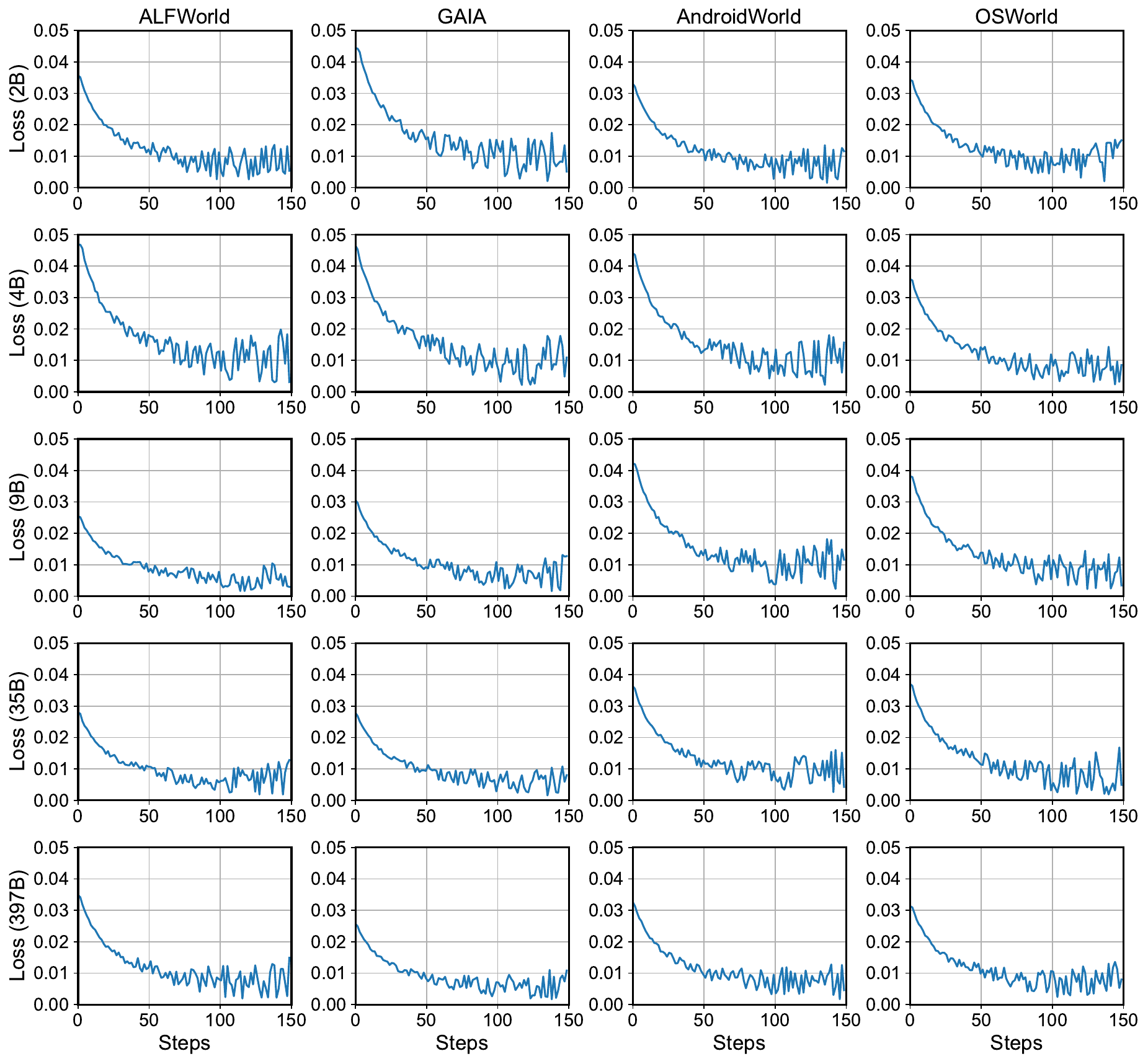}
		\caption{The value of the skill extraction loss.}
		\label{fig:loss_skill_2}
	\end{figure}

	As illustrated in \cref{fig:loss_skill_1,fig:loss_skill_2}, the skill extraction loss exhibits consistent convergence across all settings. This demonstrates that the evolution-aware skill reward provides a stable learning signal for improving the agent's skill extraction capability, even though the policy and the distribution of useful skills continuously evolve during training.
	\clearpage
	\subsubsection{Velocity Loss}
\begin{figure}[h]
		\centering
		\includegraphics[width=\linewidth]{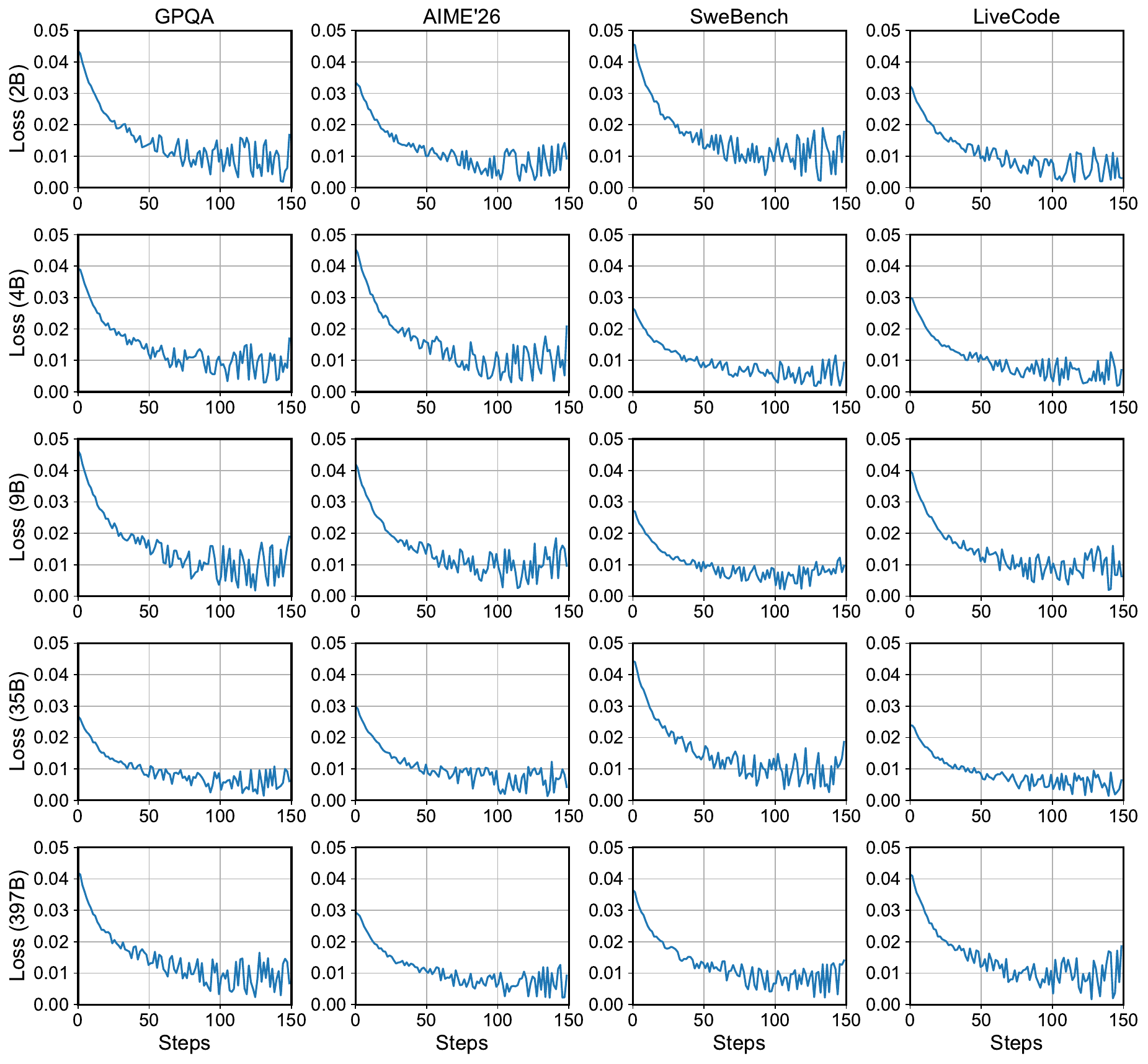}
		\caption{The value of the velocity field loss. Its stable convergence ensures that the learned velocity field can generalize the skill-induced transformation from limited trajectory samples to a broader trajectory space, thereby enabling reliable simulation of long-term policy evolution.}
		\label{fig:loss_v_1}
	\end{figure}

\begin{figure}[h]
		\centering
		\includegraphics[width=\linewidth]{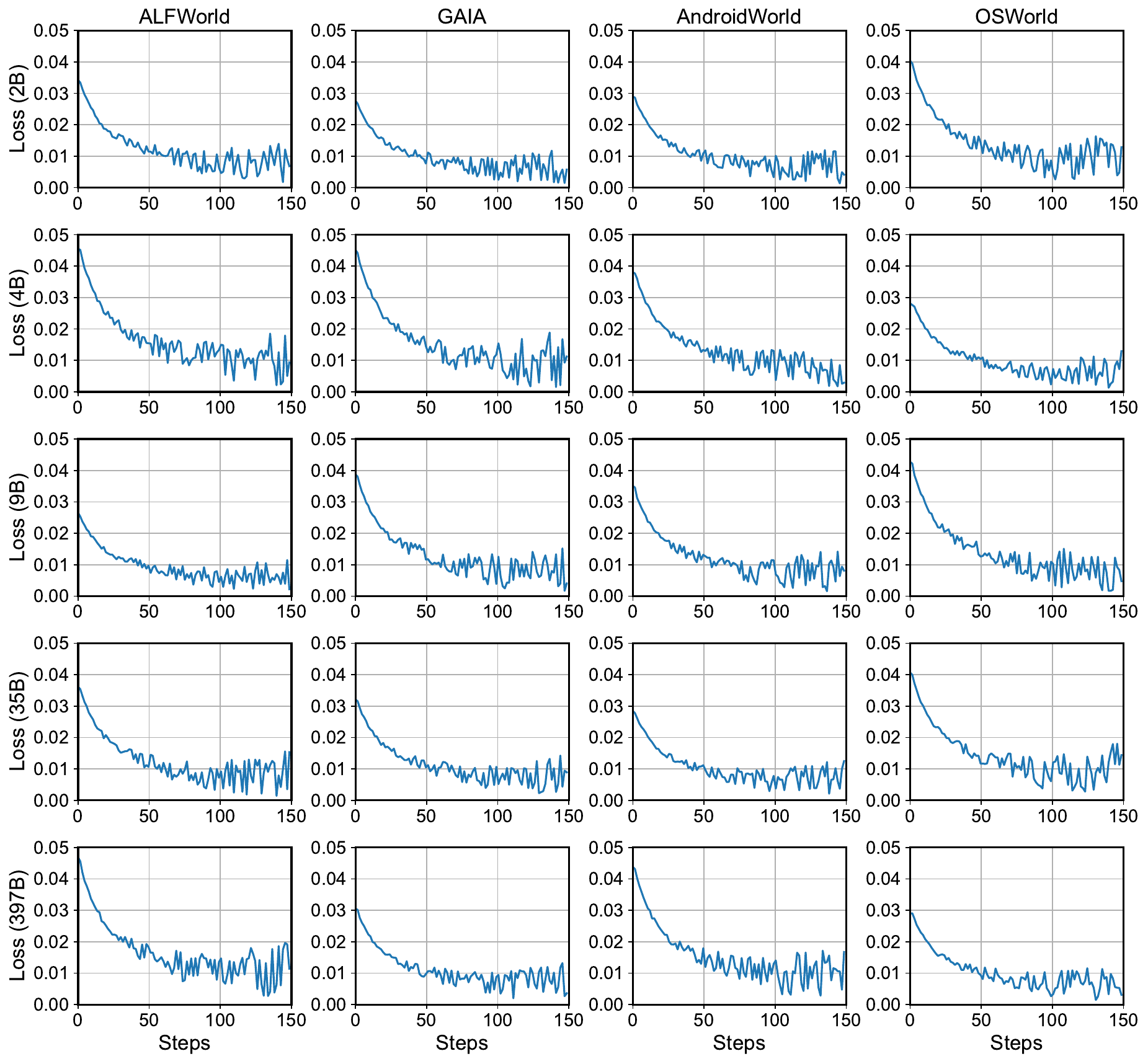}
		\caption{The value of the velocity field loss.}
		\label{fig:loss_v_2}
	\end{figure}

	As shown in \cref{fig:loss_v_1,fig:loss_v_2}, the flow-matching loss decreases steadily and remains stable at a low level across tasks and model scales. The convergence of this objective is particularly important because the learned velocity field is subsequently used to estimate the skill-induced trajectory distribution and compute the evolution-aware skill reward. An inaccurate or unstable velocity field would introduce noise into skill evaluation. Therefore, the stable convergence observed here provides a reliable foundation for evaluating skill quality and jointly optimizing skill extraction and policy evolution.
	
	\clearpage
	\subsection{Run Time}
	We compare the training time of \alg{} with all baselines on four representative benchmarks spanning mathematical reasoning (AIME), software engineering (SWE-bench), embodied decision making (ALFWorld), and GUI control (AndroidWorld). The runtime increases with task horizon and interaction complexity for all methods, with AndroidWorld requiring the largest cost due to its long-horizon visual interaction.
	
	Compared with GRPO, \alg{} incurs a moderate average overhead of $1.48\times$, mainly due to skill-conditioned trajectory modeling and velocity-field optimization. Importantly, its cost remains close to that of existing skill-based self-evolution methods, being only $12.2\%$ slower than SEED on average. Since velocity-field evolution is performed in the trajectory-representation space, it avoids repeatedly performing expensive policy internalization and environment rollouts for long-term skill evaluation. Thus, \alg{} maintains a practical per-iteration runtime while enabling evolution-aware skill evaluation across diverse agentic environments.
	
	\begin{table*}[h]
		\centering
		\caption{Training time (minutes per self-evolution iteration) across four representative benchmarks. All methods use the same model (397B) and hardware configuration.}
		\label{tab:runtime_baselines}
		\begin{tabular}{lcccc}
			\toprule
			Method & AIME & SWE-bench & ALFWorld & AndroidWorld \\
			\midrule
			GRPO     & 13.5 & 37.6 & 50.0 & 64.4 \\
			ReSkill  & 15.7 & 43.8 & 58.4 & 75.2 \\
			Skill-SD & 14.5 & 40.2 & 53.7 & 69.1 \\
			SDAR     & 17.5 & 48.8 & 65.2 & 84.0 \\
			OPID     & 18.8 & 52.5 & 70.2 & 90.5 \\
			SEED     & 17.7 & 49.3 & 65.9 & 85.1 \\
			\alg{}   & 19.8 & 55.3 & 74.1 & 95.7 \\
			\bottomrule
		\end{tabular}
	\end{table*}
\end{document}